\documentclass[pdflatex,sn-apa]{sn-jnl}
\usepackage{float}
\usepackage{graphicx}%
\usepackage{multirow}%
\usepackage{amsmath,amssymb,amsfonts}%
\usepackage{amsthm}%
\usepackage[title]{appendix}%
\usepackage{xcolor}%
\usepackage{textcomp}%
\usepackage{manyfoot}%
\usepackage{booktabs}%
\usepackage{adjustbox}%
\usepackage{algorithm}%
\usepackage{algorithmicx}%
\usepackage{algpseudocode}%
\usepackage{listings}%
\usepackage{setspace}

\usepackage{graphicx}
\usepackage{url}
\usepackage{tabularx} 
\usepackage{booktabs} 
\usepackage{enumitem}
\usepackage{array}
\usepackage{tikz}
\usetikzlibrary{arrows.meta, positioning}

\usepackage{newtxtext}
\usepackage{newtxmath}

\usepackage{bm}
\usepackage[T1]{fontenc}

\theoremstyle{thmstyleone}%
\theoremstyle{thmstyletwo}%

\theoremstyle{thmstylethree}%

\begin{document}

\title[The Commercial Future of Large Language Models]{The Commercial Future of Large Language Models: Revenue Diversification through Advertising-Based Monetization}

\author*[1]{\fnm{Grzegorz} \sur{Chodak}}\email{grzegorz.chodak@pwr.edu.pl}
\author[1]{\fnm{Kamil} \sur{Adamczewski}}\email{kamil.adamczewski@pwr.edu.pl}
\author[1]{\fnm{Wiktoria} \sur{Mieleszczenko-Kowszewicz}}\email{wiktoria.kowszewicz@gmail.com}
\author[1]{\fnm{Tomasz} \sur{Kajdanowicz}}\email{tomasz.kajdanowicz@pwr.edu.pl}
\author[1]{\fnm{Jan} \sur{Kocoń}}\email{jan.kocon@pwr.edu.pl}
\author[1]{\fnm{Maciej} \sur{Piasecki}}\email{maciej.piasecki@pwr.edu.pl}
\author[1]{\fnm{Przemysław} \sur{Kazienko}}\email{przemyslaw.kazienko@pwr.edu.pl}

\affil*[1]{\orgdiv{Department of Artificial Intelligence},
  \orgname{Wrocław University of Science and Technology},
  \orgaddress{\street{Wyb. Stanisława Wyspiańskiego 27},
    \city{Wrocław}, \postcode{50-370}, \country{Poland}}}


\abstract{
The rapid adoption of large language models (LLMs) has created new opportunities for AI-enabled services while raising concerns about their long-term economic sustainability. As competition intensifies and deployment costs remain substantial, providers must identify effective monetization strategies capable of generating sustainable revenues while maintaining user engagement. Among the emerging commercialization approaches, advertising-based monetization has attracted increasing attention due to its potential to subsidize user access and expand revenue opportunities beyond subscriptions and usage-based pricing.
This study examines the role of advertising-based monetization within the broader ecosystem of LLM revenue models from a revenue management perspective. The paper makes three contributions. First, it develops a taxonomy of twelve revenue models employed by LLM providers and groups them into five categories of revenue generation mechanisms. Second, it analyzes the strategic role of advertising as a complementary revenue source within diversified monetization portfolios. Third, it introduces an agent-based simulation model to evaluate the economic consequences of advertising-based and hybrid monetization strategies.
The simulation results indicate that advertising can become a significant source of revenue for LLM providers, but its effectiveness depends strongly on its impact on customer retention. While aggressive advertising may increase short-term revenues, excessive monetization can lead to higher user attrition and reduce long-term profitability. In contrast, hybrid strategies that combine advertising with subscription-based access may achieve superior long-term performance by balancing monetization intensity with user retention. Sensitivity analyses further demonstrate that the relative attractiveness of alternative monetization strategies depends critically on user responses to advertising and resulting churn dynamics.
The study contributes to the emerging literature on revenue management in AI-driven services by highlighting the opportunities and limitations of advertising-based monetization in LLM ecosystems. The findings provide managerial insights into the design of sustainable and diversified revenue strategies for generative AI platforms.
}




\maketitle

\section{Introduction}\label{sec1}

The well-known economic principle that ``there is no such thing as a free lunch'' 
\citep{Marks2006} also applies to large language models (LLMs). The popularity of 
LLMs, a class of generative artificial intelligence (AI) \citep{feuerriegel2024generative}, 
has grown rapidly in recent years. Beyond their technological capabilities, generative 
AI technologies are increasingly recognized as a transformative force in digital 
platform ecosystems and electronic markets, enabling new forms of value creation 
 and interaction between market participants \citep{banh2023generative}. 
The rapid diffusion of these technologies is illustrated by the adoption trajectory of 
ChatGPT, which reached one million users within five days of launch and surpassed 
100 million users within two months \citep{Mollman2022}.

However, the rapid expansion of LLM-based services is accompanied by substantial 
computational and financial costs. As the number of users and the volume of queries 
increase, the infrastructure required to support model inference and deployment must 
scale accordingly, generating significant operational expenses. In many digital markets, 
platform-based business models rely on indirect monetization mechanisms. For example, 
social media platforms typically provide services free of charge while monetizing 
user attention and data through advertising. This raises a fundamental economic question 
in the context of LLM deployment: who ultimately bears the cost of providing and 
maintaining these AI services?

At present, most LLM providers rely primarily on subscription-based access and 
usage-based API pricing models. Nevertheless, it remains unclear whether these 
revenue streams are sufficient to offset the substantial costs associated with 
training, deploying, and operating large-scale models. These challenges highlight 
broader uncertainties regarding the long-term sustainability and commercial 
viability of LLM-based services. Recent revenue management research emphasizes that sustainable growth increasingly depends on the ability to diversify revenue streams and reduce dependence on a single source of income. In particular, \citet{khandai2026optimizing} argue that revenue diversification has become a strategic imperative for long-term business sustainability, while \citet{ernestivita2026leveraging} demonstrate that combining multiple revenue sources can improve organizational performance and resilience. These observations are particularly relevant for LLM providers, whose high infrastructure costs create pressure to explore complementary monetization mechanisms beyond subscriptions and API fees.

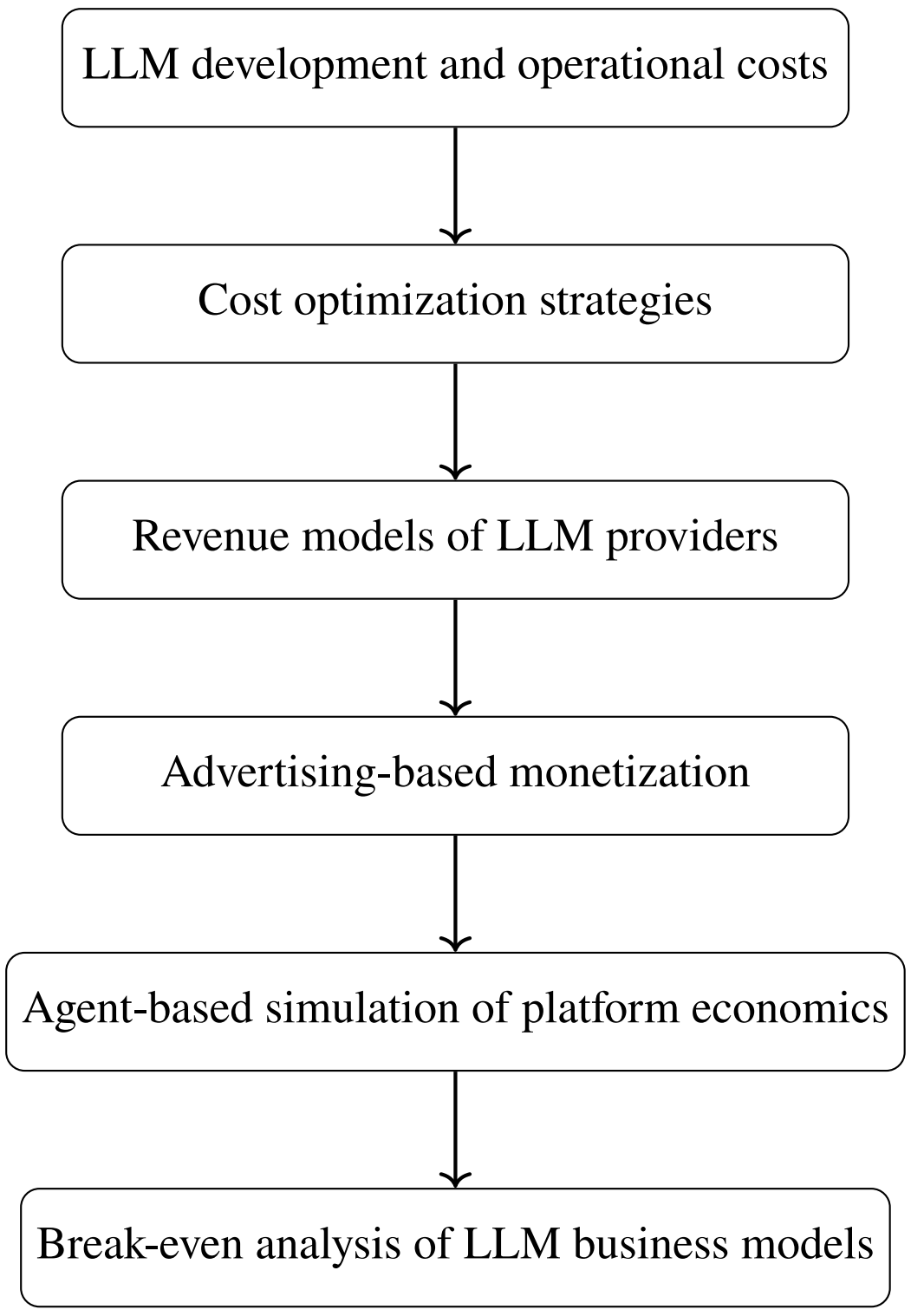
\begin{figure}[t]
\centering
\begin{tikzpicture}[
node distance=1.8cm,
box/.style={rectangle, draw, rounded corners, align=center, minimum width=6cm, minimum height=0.9cm},
arrow/.style={->, thick}
]

\node[box] (costs) {LLM development and operational costs};

\node[box, below of=costs] (optimization) {Cost optimization strategies};

\node[box, below of=optimization] (revenue) {Revenue models of LLM providers};

\node[box, below of=revenue] (ads) {Advertising-based monetization};

\node[box, below of=ads] (simulation) {Agent-based simulation of platform economics};

\node[box, below of=simulation] (breakeven) {Break-even analysis of LLM business models};

\draw[arrow] (costs) -- (optimization);
\draw[arrow] (optimization) -- (revenue);
\draw[arrow] (revenue) -- (ads);
\draw[arrow] (ads) -- (simulation);
\draw[arrow] (simulation) -- (breakeven);

\end{tikzpicture}
\caption{Conceptual framework linking cost structures, monetization strategies, and economic sustainability of LLM platforms.}
\label{fig:framework}
\end{figure}

A useful analogy can be drawn with the early development of web search engines. In the late 1990s, Google's search engine had already become a widely used digital service, yet the company had not established a clear monetization strategy. At the time, the creators even emphasized that the search interface would remain free of advertising. Over time, however, advertising became the dominant revenue model supporting the operation of the platform. A similar trajectory may emerge for LLMs, as providers seek sustainable monetization strategies capable of covering the substantial costs of training and maintaining these systems \citep{chodak2025exploring}.

Despite the growing interest in generative AI technologies, the economic foundations of LLM deployment remain insufficiently understood. In particular, limited attention has been devoted to the interplay between cost structures, monetization strategies, and the long-term sustainability of LLM-based digital platforms.

To address this gap, the present study develops a conceptual framework that links cost structures, monetization strategies, and the economic sustainability of LLM-based platforms. Figure~\ref{fig:framework} illustrates the conceptual framework linking the key elements analyzed in this study. The specific research objectives of the article are outlined in Section \ref{sec:Research_Q}.

The structure of this article is as follows. The first section discusses the cost-related challenges faced by LLM providers. This is followed by an analysis of the cost optimization methods applied in LLMs. The most extensive section of the article explores various revenue models adopted by LLM providers, paying particular attention to advertising-based approaches. The discussion includes an analysis of different implementation strategies and is complemented by a simulation-based evaluation of their economic implications. The final section presents the revenue/cost equation for LLM providers and proposes a method to determine the break-even point under two fundamental revenue models.

This study makes three main contributions to the literature on digital platform economics and AI-enabled services.
First, it proposes a conceptual framework for analyzing the economics of LLM deployment by integrating cost structures with monetization strategies.
Second, it develops a taxonomy of revenue models adopted by LLM providers.
Third, it introduces a simulation-based approach to evaluating the economic sustainability of advertising-supported LLM platforms.

\section{Related work}

Research on large language models (LLMs) has expanded rapidly in recent years, spanning technological, organizational, and economic perspectives. Early studies primarily focused on advances in neural network architectures, language understanding, and model scaling capabilities \citep{vaswani2017attention,brown2020language,chowdhery2023palm,touvron2023llama}. More recently, however, researchers have begun to examine the broader implications of LLMs for digital services, business models, and platform ecosystems. Beyond their technological significance, LLMs have emerged as commercial products and services that require sustainable monetization strategies capable of balancing substantial development and operating costs with long-term revenue generation.

Generative artificial intelligence has been identified as a transformative force in digital markets, creating new opportunities for value creation, service innovation, and platform-based interactions \citep{banh2023generative}. Similarly, assistant platforms have emerged as a new class of AI-enabled digital intermediaries that coordinate interactions among users, applications, and digital services \citep{schmidt2023assistant}. From this perspective, LLMs should not be viewed solely as technological artifacts but also as components of broader digital ecosystems. More generally, artificial intelligence is increasingly considered a key driver of digital market transformation and platform evolution \citep{alt2021electronic}. This platform perspective is particularly useful because many contemporary LLM providers operate large-scale digital services that connect users, developers, and organizations through shared AI infrastructures. Consequently, theories developed in the context of digital platform ecosystems provide a valuable foundation for analyzing LLM commercialization strategies. Digital platforms may enhance firm competitiveness by facilitating ecosystem-based innovation, stakeholder co-engagement, and more effective utilization of resources \citep{talwar2024open}. This perspective is particularly relevant to LLM providers, whose competitive position increasingly depends not only on model performance but also on their ability to develop platform ecosystems connecting users, developers, enterprises, and complementary service providers.

Recent studies increasingly discuss generative AI not only as a technological innovation but also as a commercial service delivered through cloud-based infrastructures and AI-as-a-Service models \citep{feuerriegel2024generative}. These developments have shifted attention toward questions of value capture, pricing, monetization, and sustainable business model design. The commercialization of LLMs has therefore generated growing interest in the business models that support their development and operation.

Previous research has demonstrated that digital platforms rarely rely on a single source of revenue. Instead, successful platform operators typically combine multiple monetization mechanisms, including subscriptions, transaction fees, premium services, ecosystem partnerships, and advertising revenues \citep{parker2005two,jacobides2018towards,hein2020digital}. The ability to balance value creation and value capture is widely regarded as a fundamental determinant of platform sustainability.

Research on platform ecosystems further suggests that digital platforms continuously evolve their monetization mechanisms as they scale and mature. Early-stage platforms often prioritize user acquisition and ecosystem growth, whereas mature platforms increasingly focus on revenue optimization and profitability \citep{jacobides2018towards,hein2020digital}. Historical examples such as web search engines, social media platforms, and online marketplaces illustrate how firms progressively diversify their revenue sources to reduce dependence on individual business models and improve long-term sustainability.

The importance of revenue diversification has received increasing attention in the revenue management literature. Rather than relying on a single source of income, organizations are encouraged to develop diversified revenue portfolios that improve resilience, reduce business risk, and enhance profitability. Recent studies emphasize that strategic revenue diversification can significantly contribute to sustainable business growth and financial stability \citep{khandai2026optimizing}. Similarly, \citet{ernestivita2026leveraging} demonstrate that combining multiple revenue streams may improve organizational performance while reducing vulnerability to market fluctuations. Evidence from digital service markets further suggests that users are willing to adopt diversified service offerings when additional services create clear customer value \citep{kapoor2026consumers}.

These observations are particularly relevant for providers of LLM-based services. The substantial costs associated with model development, training, alignment, deployment, and inference create strong incentives to diversify monetization mechanisms \citep{feuerriegel2024generative}. Revenue management research suggests that firms facing high fixed costs and uncertain demand increasingly rely on diversified revenue portfolios to improve profitability and business resilience \citep{khandai2026optimizing,ernestivita2026leveraging}. Although subscription-based access and usage-based pricing currently dominate the market, increasing competition and declining inference costs may reduce their long-term profitability. Consequently, providers are actively exploring complementary revenue streams that can support sustainable growth while maintaining user engagement, similarly to other digital platform ecosystems \citep{hein2020digital,jacobides2018towards}. This development is consistent with the broader shift toward service-oriented monetization in digital platform ecosystems. \cite{ofulue2026designing} conceptualize monetization as a multi-actor process of value co-creation in which organizations commercialize not only underlying digital resources but also associated insights, applications, analytics, and services. A similar perspective is relevant to LLM platforms, whose value propositions may encompass model access, computational infrastructure, customization services, data-related capabilities, and complementary applications.

The increasing diversity of commercialization approaches adopted by LLM providers creates substantial conceptual complexity. Existing studies typically discuss individual monetization mechanisms or specific provider strategies, but they rarely offer systematic classifications that facilitate comparison across alternative business models. Taxonomies have been widely recognized as effective instruments for organizing complex technological and business phenomena and for supporting theory development in information systems research \citep{moller2022designing}. As the number of commercialization strategies adopted by LLM providers continues to increase, a structured taxonomy can facilitate comparison, analysis, and future research.

Among the various revenue diversification mechanisms available to digital service providers, advertising occupies a particularly important position because of its ability to monetize large user bases while preserving low barriers to entry.

Another important stream of research concerns digital advertising. Advertising-supported business models have historically played a central role in the economics of search engines, social media platforms, and content providers \citep{evans2009economics,goldfarb2014different}. Advertising allows firms to subsidize user access while generating revenues from advertisers seeking access to user attention. Prior studies have extensively analyzed the economics and pricing mechanisms of online advertising, particularly CPM and CPC models, and their implications for platform operators and advertisers \citep{asdemir2012dynamics}. In platform markets, advertising revenues often complement other monetization mechanisms and enable providers to balance user acquisition and profitability objectives \citep{hein2020digital,jacobides2018towards}. However, excessive advertising may negatively affect user satisfaction and increase customer churn, creating a trade-off between short-term revenue generation and long-term customer retention. While these mechanisms have been extensively studied in traditional digital platforms, considerably less attention has been devoted to advertising in AI-driven conversational systems. Recent studies on generative AI have primarily focused on technological capabilities, adoption, and societal implications, while the economic consequences of integrating advertising into LLM-based services remain largely unexplored \citep{banh2023generative,feuerriegel2024generative}.

\subsection{Research gap}

Despite the growing body of literature on generative AI, digital platforms, and revenue management, important gaps remain. Existing studies primarily focus on technological capabilities, model performance, adoption, or societal implications of LLMs \citep{banh2023generative,feuerriegel2024generative}. Comparatively little attention has been devoted to the commercialization strategies of LLM providers, the classification of their revenue models, and the role of revenue diversification in ensuring economic sustainability. While prior research has extensively examined platform ecosystems and value capture mechanisms in digital markets \citep{parker2005two,jacobides2018towards,hein2020digital}, only limited attention has been paid to the revenue management challenges associated with AI-based services. Similarly, recent studies emphasize the importance of revenue diversification for sustainable business growth and organizational resilience \citep{khandai2026optimizing,ernestivita2026leveraging}, yet these insights have rarely been applied to LLM providers. Furthermore, the potential of advertising-based monetization within LLM ecosystems remains largely unexplored, despite the central role of advertising in many successful digital platform business models \citep{evans2009economics,goldfarb2014different}. Moreover, existing studies rarely integrate perspectives from platform economics, revenue management, and generative AI commercialization within a single analytical framework.

To address these gaps, this study develops a taxonomy of revenue models adopted by LLM providers and investigates the role of advertising-based monetization as a complementary revenue stream within diversified revenue portfolios. By integrating insights from platform economics, revenue management, and generative AI commercialization, the study contributes to a better understanding of the economic sustainability of LLM-based services.

\section{Research questions and research design}\label{sec:Research_Q}

The literature review reveals three important gaps. First, existing studies provide limited insights into how the growing variety of LLM monetization approaches can be systematically classified. Second, although advertising constitutes one of the most important revenue mechanisms in digital markets, its role within LLM ecosystems remains insufficiently understood. Third, little is known about how revenue diversification influences the long-term economic sustainability of LLM providers.

To address these gaps, the present study investigates the following research questions:

\begin{itemize}
\item[RQ1:] What revenue models are currently employed by providers of large language models and how can they be systematically classified?

\item[RQ2:] How can advertising-based monetization complement existing revenue models adopted by LLM providers?

\item[RQ3:] What role does revenue diversification play in the economic sustainability of LLM platforms?
\end{itemize}

The research questions are operationalized through the following research objectives:

\begin{enumerate}
\item To develop a taxonomy of revenue models employed by LLM providers.
\item To investigate the role of advertising-based monetization within LLM ecosystems.
\item To assess the implications of revenue diversification for the economic sustainability of LLM platforms.
\end{enumerate}

To achieve these objectives, the study combines three complementary methodological components. First, a structured review of the literature and industry sources is conducted to identify and analyze the revenue models currently employed by LLM providers. Second, a taxonomy of revenue models is developed to provide a systematic classification of commercialization approaches adopted by LLM providers. Third, an agent-based simulation model is used to explore the potential impact of advertising-based monetization on revenue generation, profitability, and platform sustainability under alternative scenarios.

\section{Methodology}
\label{sec:Methodology}

This study adopts a multi-method research design that combines structured literature review, market analysis, conceptual modeling, and simulation-based experimentation. The integration of qualitative and quantitative approaches enables a comprehensive examination of the economic foundations of large language model (LLM) deployment.

Sections~\ref{sec:LLM-costs}, \ref{sec:LLM-optimisation}, and \ref{sec:LLM-revenu_models} are primarily based on a structured review of academic literature complemented by an analysis of industry reports, technical documentation, and publicly available information on LLM providers. Section~\ref{sec:LLM-costs} identifies and systematizes the key cost components associated with the development and operation of LLM systems, including data acquisition, model training, alignment, and inference infrastructure. In addition to published sources, the analysis draws on empirical insights obtained from the Polish Large Language Model (PLLuM) project, which provided practical observations regarding the cost drivers associated with large-scale model development.

Section~\ref{sec:LLM-optimisation} synthesizes existing approaches aimed at improving the computational and economic efficiency of LLMs. The review focuses on widely adopted optimization techniques, including model compression, parameter-efficient fine-tuning, and inference optimization methods. Section~\ref{sec:LLM-revenu_models} examines existing monetization strategies employed by LLM providers and develops a taxonomy of twelve revenue models, which are organized into five broader strategic categories based on similarities in their economic logic and implementation.

Subsection~\ref{sec:ads_based_model} introduces an original conceptual contribution of the study. The proposed advertising-based monetization framework is developed using analogical reasoning grounded in the historical evolution of internet search engine business models, particularly the transition toward advertising-supported monetization observed in platforms such as Google Search. This analogy provides a conceptual foundation for evaluating the potential role of advertising within LLM-based digital services.

Section~\ref{sec:Simulation} presents the quantitative component of the study. A custom agent-based simulation model was developed to analyze the economic dynamics of alternative LLM monetization strategies. The model captures interactions between users and the platform, incorporating variables such as operational costs, advertising revenues, subscription uptake, and user churn. Two monetization scenarios are examined, enabling the analysis of different configurations of advertising-supported and hybrid revenue models.

Finally, Section~\ref{sec:Break_even_point} introduces an analytical framework for estimating break-even points for LLM providers. The framework integrates both fixed and variable cost components with revenue streams generated under alternative monetization strategies. This analytical approach allows for the evaluation of the economic sustainability of different business models for LLM-based digital services.

Overall, the combination of literature synthesis, conceptual modeling, simulation analysis, and analytical cost modeling enhances the robustness of the study and enables a multidimensional examination of the economics of LLM deployment.

\section{Development and maintenance costs of LLMs}
\label{sec:LLM-costs}

The growing adoption of LLMs has prompted discussion about various monetization strategies. However, before discussing the revenue models of LLM providers, the issue of costs associated with building and maintaining them will be briefly examined.
The development and maintenance of LLMs involve substantial financial investments, encompassing various stages, from initial training to ongoing operational support. 

\subsection{Development costs}

The initial phase of LLM development is marked by significant expenses, primarily due to the computational resources required for training. Training state-of-the-art models necessitates extensive hardware, such as Graphics Processing Units (GPUs), and considerable energy consumption. Training large models like GPT-3 can cost approximately \$ 1.4 million per session, involving thousands of GPUs and substantial electricity usage \citep{DeeperInsights2023}. The exact cost of pre-training LLMs depends on a number of factors: primarily the architecture of the models and their size \citep{sachdeva2024train} - the number of parameters, as well as the infrastructure components (type and number of GPUs), and the cost of energy sources. The hyperparameters for training the model, such as the number of epochs or the learning rate, are also important. In general, the cost of a model depends on its generality and quality. In general, both the generality and quality of a model are key cost drivers. More general-purpose models typically require larger architectures and must be trained on a broader range of tokens. Additionally, model quality tends to correlate positively with model size and training complexity. To address the inherent trade-offs between the generality, quality, and cost of the model, \cite{Aryan2023} proposed a dedicated framework for the generalization, evaluation, and cost modeling of LLM.

To the costs of LLM training must be added the costs of acquiring the data on which the model is trained. These costs are difficult to estimate accurately because they depend on the type of data. In the case of publicly available resources such as Common Crawl (https://commoncrawl.org/), the acquisition costs will be relatively small, compared to language resources that have to be paid for or human-generated instructions. The acquisition, collection and processing of large amounts of data requires significant storage and processing capabilities.

To account for all model development costs, all costs associated with model fine-tuning \citep{xia2024understanding} and alignment \citep{ji2024aligner}, \citep{bai2025dcrlrec} should be added to the cost of pre-training the model. These costs are much lower than pre-training costs from the point of view of time and necessary computing power, but should not be overlooked in the overall cost calculation. The cost of fine-tuning models depends on the cost of acquiring data for fine-tuning, as well as the cost of the fine-tuning process itself. At a high level of generality, it can be said that the process of acquiring data for fine-tuning is costly because it requires the preparation of specialized data, often created or annotated by experts. The tuning process itself depends on the method of tuning and the amount of data on which the model is to be tuned. It is worth noting that a significant share of the total cost of alignment usually comes from labor costs if alignment is the human evaluation of the models' responses. In the case of fine-tuning, a significant cost is usually the cost of data preparation, especially if the data is prepared by humans rather than generated automatically.

Often, costs are involved in the process of creating LLMs, the value is difficult to accurately estimate before the project starts. For example, during the creation of a Polish LLM (PLLuM - https://pllum.org.pl/) from scratch, a significant part of the costs were activities concerning the acquisition of texts from content providers (publishers, news agencies, etc.), as well as costs concerning the verification of the possibility of using open datasets in accordance with the law (e.g., in accordance with the AI Act).

\subsection{Maintenance costs}

Post-deployment, maintaining LLMs incurs ongoing expenses related to model output quality, model relevance, and the underlying infrastructure required for inference. Deploying LLMs for real-time applications demands a scalable, high-availability infrastructure capable of processing large volumes of user queries with low latency.

The cost of providing inference services depends heavily on both the number and type of queries, as well as on the latency requirements imposed by the application. Ensuring consistent Quality of Service (QoS), particularly in interactive or mission-critical settings, may necessitate the use of optimized hardware accelerators, geographically distributed inference nodes, and redundant serving architectures - all of which contribute to the operational cost profile.

To compare the inference efficiency and cost-effectiveness of different models, tests should ideally be conducted on standardized datasets under controlled conditions. One example is the MMLU benchmark (Massive Multitask Language Understanding) \citep{Hendrycks2020}, available at \url{https://huggingface.co/datasets/cais/mmlu}. \cite{Appenzeller2024} provided a notable analysis showing that the inference cost of the smallest model achieving an MMLU score of at least 42 decreased by a factor of 1,000 over three years. However, as these results also highlight, the increasing popularity of such benchmarks raises concerns regarding their reliability, as models are often optimized specifically to perform well on them.

In addition to inference costs, LLMs require periodic updates, continuous fine-tuning, and alignment to maintain accuracy and relevance in dynamic environments. These processes necessitate additional computational resources, access to up-to-date datasets, and expert personnel. Moreover, maintaining a robust MLOps pipeline - including model versioning, monitoring for concept drift, and managing compliance requirements - introduces significant ongoing software maintenance costs.

Finally, the energy consumption associated with inference and maintenance constitutes an increasingly visible component of total operating costs. As sustainability becomes a strategic concern for many organizations, optimizing the energy efficiency of serving LLM has emerged as a key priority in model life-cycle management. A careful balance between model complexity, computational cost, and enterprise usability is essential for a practical and effective deployment \citep{ojuri2025optimizing}.

\begin{table}[htbp]
\caption{Cost estimation across LLM lifecycle stages}
\label{tab:llm_lifecycle_costs}
\small
\renewcommand{\arraystretch}{1.2}

\begin{tabularx}{\textwidth}{@{}Xcccc@{}}
\toprule
\textbf{Stage of LLM development} &
\textbf{Infrastructure cost} &
\textbf{Human labor cost} &
\textbf{Energy cost} &
\textbf{Time demand} \\
\midrule

1. Data acquisition for pre-training & medium & medium or high & low & medium \\
\midrule
2. Pre-training & high & low & high & high \\
\midrule
3. Data acquisition for fine-tuning and alignment & medium & medium or high & low & medium or high \\
\midrule
4. Fine-tuning & medium & medium & medium & medium \\
\midrule
5. Alignment (e.g., RLHF, DPO) & medium & high & medium & high \\
\midrule
6. Inference & medium & low & medium & low \\

\botrule
\end{tabularx}

\end{table}

The table \ref{tab:llm_lifecycle_costs} summarizes the indicative cost levels across the main stages of the LLM development and usage life-cycle, including data acquisition, model training, alignment, and inference. Each stage is evaluated across four dimensions: infrastructure cost, human labor cost, energy cost, and time demand. Values are categorized into three ordinal levels: \textit{low}, \textit{medium}, and \textit{high}.

It should be noted that the cost of human labor during the data acquisition phases (Stages 1 and 3) may vary considerably depending on the method used. In particular, automatic web scraping or dataset reuse implies moderate costs, whereas manual construction of instruction datasets or curated prompts (e.g., for fine-tuning or alignment tasks) can substantially increase labor expenses.

Furthermore, the inference stage (Stage 6) shows medium costs for infrastructure and energy; however, this is a generalization. In practice, inference costs are highly sensitive to the number and type of requests, the size of the model deployed, and the hardware used. Nevertheless, in most deployments, inference is still less costly than the pre-training phase, which justifies the \textit{medium} label in this summary.

\subsection{Cost optimization strategies for LLM deployment}
\label{sec:LLM-optimisation}

The development and deployment of large language models require substantial computational resources, making cost efficiency an important consideration for providers of LLM-based services. As model sizes and usage volumes increase, organizations must continuously seek ways to reduce training and inference costs while maintaining acceptable levels of performance.

The efficiency of LLMs is commonly evaluated using metrics related to computational requirements, memory consumption, inference latency, throughput, and energy usage \citep{patterson2021carbon,narayanan2021efficient}. These metrics provide insights into the trade-offs between model quality and operational costs, which are critical for large-scale commercial deployment.

Several optimization strategies have been proposed to improve the economic efficiency of LLMs. One widely adopted approach is quantization, which reduces the numerical precision of model parameters, thereby lowering memory requirements and inference costs \citep{dettmers2022llmint8,wang2023bitnet}. Another important technique is model pruning, which removes redundant parameters and reduces computational complexity while preserving most of the model's predictive capabilities \citep{ma2023llmpruner,xia2023shearedllama}. Knowledge distillation provides a complementary approach by transferring knowledge from large models to smaller models that can be operated at substantially lower cost \citep{timiryasov2023babyllama,gu2024minillm}.

In addition, advances in efficient training and inference frameworks have further reduced operational expenses. Techniques such as mixed-precision computation, distributed training, optimized serving architectures, and hardware-aware implementations improve resource utilization and increase throughput \citep{kalamkar2019bfloat16,rajbhandari2020zero,kwon2023efficient}. These improvements have contributed significantly to reducing the costs of deploying LLM-based services.

Despite these advances, however, the costs associated with model development, infrastructure, and large-scale inference remain substantial. Consequently, technical optimization alone is unlikely to ensure the long-term sustainability of LLM providers. The commercial viability of LLM-based services therefore depends not only on cost reduction strategies but also on effective monetization mechanisms and revenue diversification approaches.

\section{Revenue models of LLM providers}
\label{sec:LLM-revenu_models}

\subsection{Taxonomy development method}
The taxonomy proposed in this study was developed following the methodology of \citet{nickerson2013taxonomy}, which is widely used in information systems research for the systematic classification of complex phenomena.

According to this approach, taxonomy development begins with the definition of a meta-characteristic that guides the selection of dimensions and characteristics. In this study, the meta-characteristic is defined as the revenue generation mechanism employed by providers of large language models.

The object of classification consists of revenue models and monetization mechanisms adopted by LLM providers. These objects constitute the empirical basis for the development of the proposed taxonomy.
The taxonomy was developed through an iterative process that combined conceptual-to-empirical and empirical-to-conceptual reasoning.

First, a review of the academic and practitioner literature was conducted to identify monetization approaches discussed in the context of AI services, digital platforms, and software ecosystems. Second, publicly available information regarding the business models of major LLM providers was analyzed. Third, the identified revenue mechanisms were grouped into broader categories based on their underlying value capture logic.

The resulting taxonomy consists of five categories representing major categories of revenue generation mechanisms and twelve specific revenue models. The taxonomy categories were designed to provide a comprehensive classification of currently observed revenue models, although individual providers may simultaneously employ multiple models.

The taxonomy development process was considered complete when additional iterations no longer produced new categories or revenue models, consistent with the ending conditions proposed by \citet{nickerson2013taxonomy}.

\subsection{Taxonomy of revenue models}
The considerable costs associated with developing, maintaining, and optimizing LLMs necessitate the adoption of sustainable and scalable business strategies. Business model configuration is closely related to firm competitiveness, as alternative business model dimensions may influence firms' ability to create and sustain competitive advantage \citep{panchal2019developing}. In this context, revenue generation becomes a critical dimension of the LLM life-cycle, as providers must ensure that monetization not only offsets operational expenditures but also supports continuous innovation and competitive positioning. Given the diversity of application domains and customer segments, a single revenue model is unlikely to meet the varied economic imperatives of the LLM ecosystem. As a result, leading providers are pursuing diversified revenue strategies, combining multiple monetization streams to balance financial stability with market responsiveness. The following sections examine the main revenue models currently adopted by LLM providers, highlighting key approaches and their implications for both providers and users.

The emphasis on revenue diversification is consistent with recent developments in the revenue management literature. According to \citet{khandai2026optimizing}, organizations increasingly rely on diversified revenue portfolios to achieve sustainable growth and mitigate revenue volatility. Similarly, \citet{ernestivita2026leveraging} show that combining multiple revenue streams may enhance financial performance while reducing dependence on individual sources of income. Consequently, it is unlikely that a single monetization model will be sufficient to ensure the long-term sustainability of LLM providers.

\begin{figure}[htbp]
    \centering
    \includegraphics[width=1\textwidth]{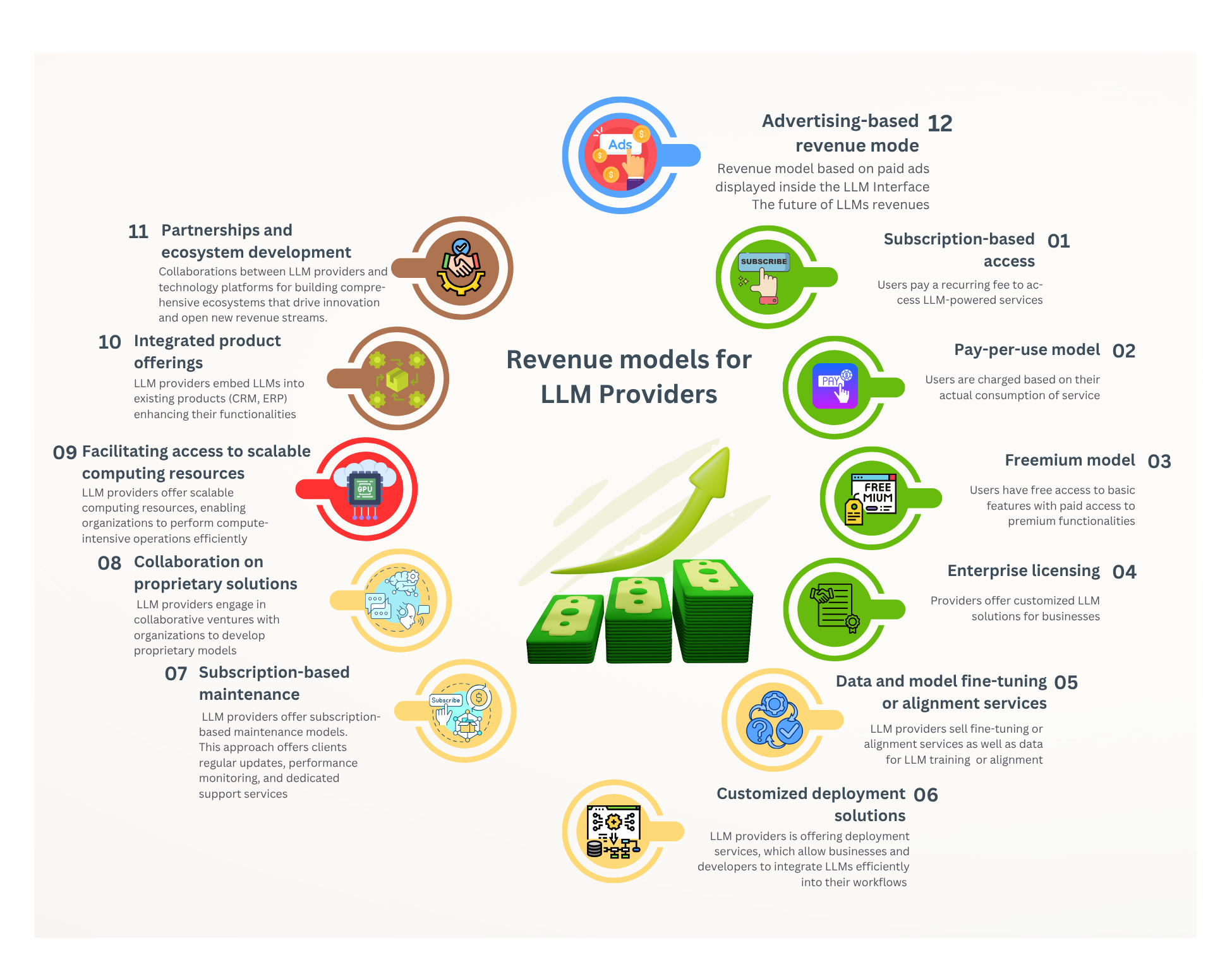}
    \caption{Revenue models for LLM providers}
    \label{fig:revenue_models}
\end{figure}

Figure~\ref{fig:revenue_models} presents an overview of 12 revenue models currently adopted or emerging in the business strategies of LLM providers. These models reflect the diverse ways in which providers monetize both direct access to LLM capabilities and complementary services built around them. It is important to emphasize that the twelve revenue models presented in this study do not constitute fully mutually exclusive categories. In real-world business practice, individual models may coexist or overlap, as companies often adopt hybrid approaches that combine elements from multiple revenue strategies to optimize profitability.

For clarity, the models are grouped into five broader categories: LLM as a product, customization and additional services, infrastructure and compute monetization, embedded or bundled solutions, and advertising-based monetization (Table~\ref{tab:llm_revenue_model_classification}). In Figure~\ref{fig:revenue_models}, these categories are visually distinguished by the use of different colored circles surrounding each revenue model icon, enabling quick identification which models belong to which class.

\begin{table}[htbp]
\caption{Classification of Revenue Models for LLM Providers}
\label{tab:llm_revenue_model_classification}
\begin{tabularx}{\textwidth}{@{}p{4cm}X@{}}
\toprule
\textbf{Category} & \textbf{Revenue Models} \\
\midrule
LLM as a Product & Subscription-based access; Pay-per-use; Freemium models (premium subscription); Enterprise licensing \\
\midrule
Customization and additional services & Fine-tuning and alignment services; Customized deployment; Subscription-based maintenance; Collaboration on proprietary solutions \\
\midrule
Infrastructure and compute monetization & Access to computing resources \\
\midrule
Embedded solutions & Integrated product offerings; Partnerships and ecosystem development \\
\midrule
Advertising-based monetization & Advertising-based model \\
\botrule
\end{tabularx}
\end{table}

\subsection{Subscription-based access}

One widely adopted approach involves subscription-based access, where users pay a recurring fee to access LLM-powered services. Subscription models ensure consistent revenue streams while enhancing customer retention through exclusive features and improved performance.
One notable example of subscription-based LLM access is OpenAI's ChatGPT service, which provides enhanced performance and additional features \citep{ChatGPT2025}. The subscription plans include Free, Plus, Pro, and Team tiers, each designed to cater to specific user requirements. The Free Plan provides entry-level access, enabling users access to selected foundation models. Users seeking enhanced performance and capabilities can opt for the Plus Plan, which includes faster response times, priority access to GPT-5, and additional advanced features. For professionals and enterprises, the Pro and Team plans offer expanded capabilities such as unlimited access to GPT-5, advanced analytics, and administrative tools for team management. These plans illustrate how subscription-based models create value by combining tiered features with clear pricing.

Subscription models foster long-term user engagement by providing consistent updates, priority support, and exclusive features. For providers, these models generate predictable revenue streams that facilitate sustained investment in research, development, and infrastructure. Additionally, users benefit from a transparent cost structure that aligns with their usage patterns and needs.

Although subscription models offer stable and predictable revenues, they also introduce significant challenges when applied to resource-intensive services, such as LLMs. One key limitation is the mismatch between fixed subscription fees and variable infrastructure costs. The marginal cost of serving a heavy user can greatly exceed that of a casual user, particularly given the compute-intensive nature of LLM inference. Without careful design of subscription tiers and usage policies, this can lead to adverse selection, eroding profitability.

Additionally, subscription models are highly susceptible to customer churn \citep{thotakura2024enhancing}. If users perceive that the value delivered does not justify ongoing costs, they may discontinue the service. This forces providers to continuously innovate and enhance their offerings to maintain customer engagement. Churn management is particularly important in the competitive LLM market, where alternative models and providers are rapidly emerging.

Moreover, subscription models do not align well with all usage patterns. In enterprise settings where LLMs are integrated into software workflows with variable query volumes, rigid subscription tiers may either disincentivize adoption or fail to adequately capture value. This explains why many providers are now exploring hybrid models that combine subscription-based access with usage-based pricing.

\subsection{Pay-per-use model}

Pay-per-use models charge users based on their actual consumption of services. This approach is particularly beneficial for businesses that require scalable AI solutions without long-term commitments. Companies such as OpenAI and other LLM providers offer APIs with metered pricing, enabling users to align costs with usage \citep{Tanner2024}.

In a pay-per-use model, costs are calculated based on usage metrics such as the number of tokens processed or requests made. LLM providers differ in how they implement pay-per-use billing. Some charge based on token volume (input and output), while others adopt per-request pricing or hybrid models that combine different usage metrics. This variation complicates cross-provider cost comparisons and demands that customers understand the fine details of each pricing structure. For example, OpenAI's API pricing for GPT models is structured to align with token consumption, with varying rates for input and output tokens. Similarly, Google's Gemini models implement dynamic pricing based on token volume and request frequency, offering businesses the flexibility to scale their AI usage according to real-time demands.

This model enables organizations to align their costs directly with operational needs, making it particularly suitable for projects with fluctuating workloads or specialized applications that do not require continuous access. An important problem from the point of view of optimizing the company's costs is choosing the right model, while ensuring an acceptable level of quality. This approach is ideal for startups and small-to-medium enterprises (SMEs) that may lack the resources for expensive subscription commitments. To mitigate the risk of uncontrolled expenses and improve cost efficiency, users increasingly adopt advanced optimization strategies \citep{chen2023frugalgpt}. These include batching requests, minimizing redundant tokens in prompts, and dynamically selecting model versions based on task requirements, using smaller, cheaper models where possible, and reserving larger, more expensive models for critical queries. Such techniques complement frameworks such as SMART (Scaling Models Adaptively for Reduced Token Fees), designed to reduce inference costs \citep{Jo2024} and can significantly improve the cost-effectiveness of pay-per-use LLM adoption. SMART allows users to define an accuracy constraint, ensuring that its generated outputs remain equivalent to those of the highest-performing LLM.

 In March 2026 subscription access prices were still not very high (Table~\ref{tab:llm-pricing}), but increases can be expected in the future. Moreover, businesses can optimize their expenditures by tailoring usage to specific projects, ensuring cost-efficiency. Table~\ref{tab:llm-pricing} presents the total price of LLM inference for an example of 10K input tokens, 20K output tokens, and 100 API calls. As can be seen, prices vary significantly from different models.

The coexistence of subscription-based and pay-per-use models reflects the diverse needs of the growing LLM user base. Subscription plans cater to users who value stability, continuous updates, and priority support, making them ideal for individuals and organizations with consistent AI needs. Conversely, pay-per-use models empower businesses to innovate flexibly and cost-effectively, particularly in dynamic and resource-constrained environments.

For providers, these models serve as complementary revenue streams that support the scalability and sustainability of LLM services. Additionally, the iterative refinement of these models, informed by user feedback and market demands, will play an important role in shaping the future of LLM adoption.

\begin{table}[htbp]
\centering
\caption{Comparison of API pricing for selected LLM models
(as of November 2, 2026)}
\label{tab:llm-pricing}

\begingroup
\footnotesize
\setlength{\tabcolsep}{3pt}
\renewcommand{\arraystretch}{1.15}

\begin{tabularx}{\textwidth}{
@{}l
>{\raggedright\arraybackslash}X
rrrr@{}
}
\toprule
Provider & Model &
\shortstack{Input\\(USD/1M)} &
\shortstack{Output\\(USD/1M)} &
\shortstack{Cost/call\\(USD)} &
\shortstack{100 calls\\(USD)} \\
\midrule
OpenAI & gpt-6-astra
& 10.00 & 50.00 & 1.1000 & 110.00 \\
OpenAI & gpt-6.1-sol
& 2.00 & 10.00 & 0.2200 & 22.00 \\
OpenAI & gpt-6.1-terra
& 1.00 & 5.00 & 0.1100 & 11.00 \\
OpenAI & gpt-6-luna
& 0.10 & 0.50 & 0.0110 & 1.10 \\

\addlinespace
Anthropic & claude-fable-5-1
& 10.00 & 50.00 & 1.1000 & 110.00 \\
Anthropic & claude-opus-5-5
& 4.00 & 20.00 & 0.4400 & 44.00 \\
Anthropic & claude-sonnet-5-5
& 2.00 & 10.00 & 0.2200 & 22.00 \\
Anthropic & claude-haiku-5-5
& 0.10 & 0.50 & 0.0110 & 1.10 \\

\addlinespace
Google & gemini-3.8-flash\textsuperscript{a}
& 0.75 & 3.75 & 0.0825 & 8.25 \\
Google & gemini-4-argon\textsuperscript{b}
& 2.00 & 10.00 & 0.2200 & 22.00 \\

\addlinespace
Mistral & mistral-large-4
& 0.70 & 2.10 & 0.0490 & 4.90 \\

\addlinespace
xAI & grok-4.7
& 2.00 & 6.00 & 0.1400 & 14.00 \\

\addlinespace
DeepSeek & deepseek-flash (off-peak)
& 0.15 & 0.60 & 0.0135 & 1.35 \\
DeepSeek & deepseek-flash (peak)
& 0.30 & 1.20 & 0.0270 & 2.70 \\
DeepSeek & deepseek-v4-pro (off-peak)
& 0.66 & 1.98 & 0.0462 & 4.62 \\
DeepSeek & deepseek-v4-pro (peak)
& 1.32 & 3.96 & 0.0924 & 9.24 \\
\bottomrule
\end{tabularx}

\par\smallskip
\begin{minipage}{\textwidth}
\footnotesize
\textit{Notes:}
All prices are in USD. Input and output rates are per one
million tokens. Each call assumes 10,000 uncached input
tokens and 20,000 billable output tokens, including reasoning
tokens where applicable. The cost per call is calculated as
\(0.01 P_{\mathrm{input}} + 0.02 P_{\mathrm{output}}\).
The final column reports the cost of 100 identical calls.
Standard processing rates apply, excluding batch discounts,
tool charges, and regional surcharges.
Claude Haiku 5.5 rates apply to prompts of up to 100,000 tokens.

\par\smallskip
\textsuperscript{a}Gemini 3.8 Flash rates apply through
December 31, 2026. From January 1, 2027, input and output
rates increase to USD~1.50 and USD~7.50 per million tokens,
respectively.

\par\smallskip
\textsuperscript{b}Gemini 4 Argon rates apply through
November 30, 2026. From December 1, 2026, input and output
rates increase to USD~4.00 and USD~20.00 per million tokens,
respectively.

\par\smallskip
DeepSeek peak hours are 01:00--04:00 and 06:00--10:00 UTC,
Monday--Friday, excluding Chinese public holidays.
All other hours are off-peak.

\par\smallskip
\textit{Source:}
Providers' official API pricing documentation,
accessed November 2, 2026.
\end{minipage}

\endgroup
\end{table}

\subsection{Freemium model}

The term "freemium" refers to a business model increasingly prevalent in commerce, characterized by the offering of two interrelated products or services or a combination thereof where one component is made available at no cost, while the complementary component is offered for purchase at a positive price \citep{Kumar2014}. The term "Freemium," introduced by venture capitalist Fred Wilson in 2006, has progressively evolved into a widely recognized business model adopted by many companies \citep{Pujol2010}. The freemium model combines free access to basic features with paid access to premium functionalities. This strategy attracts a large user base while converting some users into paying customers who need advanced features. This model effectively balances accessibility and revenue generation.

The effectiveness of freemium strategies depends not only on pricing decisions but also on users' willingness to adopt complementary paid services. Evidence from digital platform markets indicates that consumers are more likely to adopt revenue-diversified service portfolios when premium offerings provide clear additional value \citep{kapoor2026consumers}. This observation is directly relevant to LLM providers that combine free access with paid subscriptions and advanced functionality.

OpenAI's approach to providing access to ChatGPT follows a freemium model, combining a free entry-level service with paid subscriptions offering differentiated capabilities and usage allowances. Table~\ref{tab:chatgpt-plans} compares the Free, Go, Plus, and Pro plans. Whereas Free provides basic conversational assistance and limited access to additional capabilities, paid plans support different levels of usage and access to more advanced tools. Plus extends access to ChatGPT Work and Codex, while Pro offers multiple subscription tiers for different usage requirements, with Ultrafast mode available in its highest-priced tier. This structure combines freemium access with tiered subscription pricing, differentiating offerings through model availability, usage allowances, and processing speed. Feature availability and limits remain dependent on the plan, application, region, and rollout.

\begin{table}[htbp]
\centering
\caption{Comparison of individual ChatGPT subscription plans
(as of November 2, 2026)}
\label{tab:chatgpt-plans}

\begingroup
\small
\setlength{\tabcolsep}{4pt}
\renewcommand{\arraystretch}{1.15}

\begin{tabularx}{\textwidth}{
@{}l l >{\raggedright\arraybackslash}X@{}
}
\toprule
\textbf{Plan} &
\textbf{Monthly cost} &
\textbf{Selected features} \\
\midrule

Free & USD~0 &
Basic conversational assistance.
Limited access to Work and Codex capabilities;
GPT-6 Luna at Standard speed in the desktop application,
subject to rollout and usage limits. \\

\midrule
Go & USD~8 &
Entry-level paid subscription for everyday assistance
and lightweight tasks.
GPT-6 Luna at Standard speed in the desktop application,
subject to rollout and plan-specific limits. \\

\midrule
Plus & USD~20 &
Access to ChatGPT Work and Codex for more complex tasks.
GPT-6.1 Sol and GPT-6.1 Terra in Work and Codex;
Codex access through the web, command-line interface,
and IDE extension.
Additional eligible usage can be purchased with credits. \\

\midrule
Pro &
\shortstack[l]{USD~100,\\USD~200,\\or USD~500} &
Includes Plus capabilities, with subscription variants
for different usage requirements.
The USD~500 tier additionally provides access to
Ultrafast mode for supported models.
Usage remains subject to applicable plan limits
and fair-use conditions. \\

\bottomrule
\end{tabularx}

\par\smallskip
\begin{minipage}{\textwidth}
\footnotesize
\textit{Notes:}
Prices are monthly reference prices in USD;
local pricing and applicable taxes may differ.
Feature availability depends on the plan, region,
application, and rollout.
Model availability in ChatGPT Chat may differ from
availability in ChatGPT Work and Codex.
Work and Codex share subscription usage allowances.
API usage is priced separately.

\par\smallskip
\textit{Source:}
OpenAI, ChatGPT Learn documentation,
``Pricing'' and ``Models,''
accessed November 2, 2026.
\end{minipage}

\endgroup
\end{table}

\subsection{Enterprise licensing}

Enterprise licensing involves providing customized LLM solutions for businesses. These agreements often include customized deployments to meet specific industry requirements, such as data privacy and regulatory compliance, which are crucial in sectors such as healthcare and finance \citep{bartsch2025governance}.

The popularization of LLMs has sparked significant interest in licensing strategies for these enterprise solutions, as organizations seek to integrate these powerful tools into their infrastructures. Traditional software licensing models, such as perpetual or subscription-based licenses, must be adapted to meet the unique computing and deployment requirements of LLM. For example, organizations often choose between on-premises deployment to ensure data privacy and regulatory compliance, and cloud-based solutions to ensure scalability and reduce infrastructure costs \citep{brown2020language}, \citep{Bommasani2021}.

The topic of licensing language models is not trivial, as the issue of the data on which the models were taught and the copyright associated with those data remains problematic. Equally problematic are the data extracted from users in the course of using the models, especially in cases where the model is not just for the organization's members, but is exposed to external users (e.g., in the form of a chatbot).

Ethical considerations and data governance further influence companies' LLM licensing strategies. Issues such as intellectual property (IP) rights, model accountability and bias mitigation are critical to aligning licensing agreements with organizational standards \citep{Bender2021}, \citep{Weidinger2021}. For example, companies must ensure that LLM results comply with ethical guidelines while protecting proprietary data used during fine-tuning processes. In addition, there is growing interest in federated learning and tuning licenses, which allow organizations to customize LLM locally while benefiting from advances in the underlying models \citep{He2021}. Given these multifaceted concerns, the enterprise licensing framework is likely to become a topic of interest for lawyers, ethicists, linguists, as well as researchers in management and information technology in the coming years.

A subsequent major challenge in licensing LLMs lies in the substantial computational power required for inference and further training. For very large models exceeding 400 billion parameters, inference typically requires multiple high-end GPUs (e.g., NVIDIA A100 or H100 80GB), with memory and compute requirements strongly dependent on the precision mode. In 8-bit quantization, such models may require approximately 8-16 GPUs for efficient inference, whereas operating in higher precision modes (e.g., FP16 or FP32) substantially increases resource demands \citep{Stoelinga2024}. The mere running of these models represents an infrastructure investment of at least \$ 1 million, while pretraining and fine-tuning would require orders of magnitude greater computational resources. Naturally, smaller models, such as those with 12B, 7B, or 1B parameters, can be deployed on a more modest infrastructure. As a general rule, larger models tend to exhibit superior generalization performance, although there are many specific use cases where smaller models may be more appropriate. In summary, operating large-scale LLMs on private infrastructure remains a costly undertaking, typically pursued by organizations with stringent data sovereignty requirements or those seeking full control over model operation within their IT environments.

\subsection{Data and model fine-tuning or alignment services}

Offering fine-tuning or alignment services allows LLM providers to cater to specialized industries or domains. Fine-tuned models deliver better performance in niche applications, creating value for clients seeking customized solutions \citep{Panigrahi2023}. 

Organizations lacking advanced computational resources, yet requiring the fine-tuning or alignment of LLM for specific, specialized applications, can outsource such tasks to LLM providers for a fee. This model, often referred to as Model Fine-Tuning as a Service (FTaaS), represents a growing revenue opportunity for LLM providers, particularly as the demand for domain-specific AI solutions increases across industries \citep{Parthasarathy2024}.

Fine-tuning large language models involves adapting a pre-trained LLM to perform better within a specific domain or for a specialized task. For example, legal, medical, financial, or engineering sectors may require LLMs that understand specialized terminology, adhere to specific regulations, or align with domain-specific best practices. Organizations often lack the computational infrastructure, expertise, or resources required to undertake such tasks independently. This creates an opportunity for LLM providers to monetize their capabilities in several ways \citep{Nilekani2024}.

LLM providers can offer tailored fine-tuning services, including \citep{Parthasarathy2024}: data preparation and integration, custom model training, custom model alignment, model evaluation.

\subsubsection{Data preparation}

Preparing high-quality, domain-specific datasets is a critical prerequisite for the effective fine-tuning of LLMs. This process involves assisting organizations in the curation, preprocessing, and structuring of relevant data. This can also include a data annotation process. Data preparation and annotation are critical components in training LLMs, providing an additional revenue opportunity for LLM providers. The high demand for curated, high-quality datasets to fine-tune LLMs for domain-specific applications has positioned data preparation as a valuable service. 

Organizations often lack the resources or expertise to preprocess data and conduct comprehensive annotation, creating a profitable niche for LLM providers. LLM providers can monetize data preparation and annotation in the following ways:

\begin{itemize}[leftmargin=1.5em]

\item \textbf{End-to-end data annotation services} – LLM providers can offer full-scale data annotation solutions, including data cleaning, labeling, and verification. This service is particularly beneficial for industries such as the healthcare, finance, and legal sectors, where domain-specific annotations are critical to model accuracy \citep{Li2023B}.

\item \textbf{Annotation platform licensing} – Providers can develop and license annotation platforms integrated with LLM-powered tools. These platforms allow users to annotate their data interactively, guided by the model's predictions to improve efficiency and accuracy \citep{Tan2024}. Platforms can be based on pay-per-use revenue models or tiered subscription plans relying on usage levels or advanced features.

\item \textbf{Hybrid annotation services} – By leveraging LLMs to perform initial annotations and allowing human reviewers to refine and validate the outputs, providers can offer cost-efficient solutions. Charging a premium for hybrid annotation systems ensures faster turnaround times with high-quality results \citep{Tan2024}.

\item \textbf{Uncertainty-driven annotation} – Advanced strategies such as uncertainty-guided annotation allocate tasks dynamically between humans and LLMs based on the complexity of the data. Providers can charge a premium for integrating such intelligent task allocation systems into their services, as these methods reduce annotation costs while ensuring accuracy \citep{Li2023}.

\item \textbf{Domain-specific pre-annotated datasets preparation} – Providers can build libraries of pre-annotated datasets tailored for specific industries. These datasets, curated and validated by LLMs with human oversight, can be sold or licensed for recurring fees. For example, datasets in the medical or financial domains with annotated terminology can be invaluable to organizations \citep{Su2022}.

\item \textbf{Annotation-as-a-service} – Offering data annotation as a subscription-based service, where clients upload raw data to be annotated and prepared by the provider’s team and LLM infrastructure, allows for recurring revenue generation. This model is particularly suited for enterprises with continuous data annotation needs \citep{Hota2024}.

\end{itemize}

Although these monetization strategies offer revenue potential, challenges such as ensuring data privacy, scalability, and managing the quality of annotations persist. However, advancements in semi-supervised and active learning methods enable more efficient annotation processes, allowing providers to scale their offerings while reducing operational costs \citep{Tan2024}. By capitalizing on the growing demand for high-quality annotated datasets, LLM providers can position themselves not only as technology developers but also as enablers of domain-specific AI applications. This strategy not only diversifies revenue streams, but also strengthens long-term client relationships.

\subsubsection{Custom model alignment}

Alignment involves adjusting the model’s parameters using methods such as reinforcement learning with human feedback (RLHF), ensuring outputs are accurate, contextually appropriate, and aligned with ethical or regulatory constraints \citep{Ouyang2022}. Complementary to RLHF, techniques such as Direct Preference Optimization (DPO) focus on optimizing a reward model directly from human preferences, bypassing the need for reinforcement learning steps. DPO has been shown to simplify the alignment process while maintaining robust alignment performance \citep{Rafailov2023}. Another emerging approach is Knowledge Transfer Optimization (KTO), which emphasizes transferring domain-specific knowledge from smaller, specialized models to larger LLMs \citep{Saeidi2024}. This is particularly useful in scenarios where labeled domain data are limited. By integrating domain-specific datasets and incorporating explicit user feedback, custom alignment enhances the model's ability to meet unique operational needs while minimizing undesired behaviors or biases. This capability has become increasingly vital as organizations seek to leverage LLMs in environments where general-purpose responses may be insufficient. Moreover, custom alignment supports compliance with industry regulations and improves trustworthiness, making LLMs a viable tool in sensitive contexts.

Importantly, custom alignment services represent an additional revenue stream for LLM providers, as enterprises are often willing to pay a premium for models fine-tuned to their specific operational and legal requirements. The demand for such tailored alignment is growing particularly in regulated industries (e.g. healthcare, finance, legal services), where off-the-shelf LLMs do not fully meet domain-specific constraints.

\subsubsection{Evaluation and validation}

Ensuring the fine-tuned model meets performance benchmarks and satisfies client requirements. The evaluation and validation of LLMs are critical processes that ensure their performance, reliability, and alignment with specific business objectives. Model evaluation focuses on assessing models across various dimensions, such as accuracy, coherence, contextual relevance, and ethical considerations, using quantitative metrics and benchmarks \citep{Peng2023}. This step is essential to measure how well a model performs on predefined tasks and to identify areas of improvement. However, model validation emphasizes the need to ensure the robustness, generalizability, and real-world applicability of LLMs. Validation includes stress testing models in diverse and unforeseen scenarios to evaluate their ability to adapt to dynamic user inputs and varied contexts \citep{Wu2023}. Together, the evaluation and validation processes provide a comprehensive understanding of the capabilities and limitations of a model, particularly for domain-specific applications such as finance and healthcare, where precision and reliability are paramount \citep{bartsch2025governance}.

LLM providers can generate significant revenue by offering specialized evaluation and validation services tailored to industry-specific needs. For example, they can provide custom benchmarking tools, scenario-based testing frameworks, and domain-specific validation protocols to clients. These services not only identify shortcomings in models, but also ensure compliance with ethical and regulatory standards, such as GDPR or HIPAA, when applicable \citep{Kong2024}. Furthermore, validation efforts can include A/B testing of models during the deployment phases, helping organizations choose the most effective configuration for their needs \citep{sollner2025chatgpt}. By offering these services, LLM providers can position themselves as indispensable partners in the development and deployment of trustworthy AI solutions, creating new revenue streams.

\subsection{Customized deployment solutions}

The other revenue stream for LLM providers is the offer of deployment services, which allow businesses and developers to integrate LLMs efficiently into their workflows without the burden of managing complex AI infrastructure.

\subsubsection{Model hosting (cloud-based deployment)}

LLM providers offer cloud-based hosting solutions, where fine-tuned models are deployed on high-performance servers. Clients access these models through APIs, enabling integration into applications without requiring extensive computational resources. Cloud-based LLM deployment ensures automatic scaling, continuous updates, and optimized performance \citep{Wu2024}.

Moreover, cloud-based hosting follows a pay-as-you-go or subscription-based pricing model, ensuring flexibility for different use cases. Companies such as OpenAI, Anthropic, and Cohere offer API-based access to LLMs, allowing developers to fine-tune and integrate models with minimal overhead \citep{Zhang2023}. Additionally, AI solutions such as the Hugging Face’s Inference API and Google Vertex AI enable businesses to select and deploy models without requiring in-depth machine learning expertise \citep{Parthasarathy2024}.

The cost of incorporating LLMs can range from a few cents for on-demand use cases to upwards of \$20,000 or even more per month for hosting a single instance on the cloud \citep{TensorOps2023}.

\subsubsection{Edge deployment (On-premises \& private cloud solutions)}

For industries with strict data governance, security, and latency requirements, on-premises deployment of LLMs offers a viable alternative to cloud hosting. Edge deployment allows organizations to host and process AI models locally, ensuring full control over sensitive data and reducing reliance on third-party cloud providers. This is particularly relevant in the healthcare, finance, and government sectors, where compliance with regulations such as GDPR, HIPAA, and CCPA is crucial \citep{Mensch2024}.

A growing number of AI providers, including Microsoft Azure AI, IBM Watson, and private AI startups, now offer LLM deployment on customer-owned hardware. This approach enhances data privacy and allows businesses to tailor AI systems to specific infrastructure constraints \citep{Murgia2025}.

Moreover, hybrid solutions, where companies combine cloud-based and edge-deployed models, are gaining traction. These architectures ensure cost efficiency and regulatory compliance, allowing organizations to process sensitive data on-premises while leveraging cloud-based models for less critical tasks \citep{Cheema2025}.

The choice between cloud-based, edge deployment, and hybrid solutions often depends on factors such as latency, security, cost, and compliance.

\subsection{Subscription-based maintenance}

In order to increase revenue streams, LLM providers may adopt subscription-based maintenance models. This approach offers clients regular updates, performance monitoring, and dedicated support services. This is required to ensure that the AI models remain aligned with dynamic requirements \citep{Wu2024}.

\subsubsection{Regular updates}

AI models require frequent updates to adapt to new data and changing domain-specific requirements. Subscription-based maintenance facilitates continuous model enhancement. Providers routinely update models to incorporate the latest data, improving accuracy and relevance. This approach ensures that the models evolve alongside emerging trends.

Additionally subscription-based maintenance enables adaptation to domain shifts: as industries evolve, so do their linguistic and operational nuances. Regular updates allow models to adjust to these shifts.

\subsubsection{Performance monitoring}

Ensuring optimal model performance is critical for client satisfaction. Through subscription-based services, providers may offer real-time monitoring and implementing tools that continuously assess model outputs to detect and rectify anomalies promptly. This vigilance helps in maintaining the reliability of LLMs.

Subscription-based maintenance also enables scalability assessments, which means evaluating the model's performance under varying loads to ensure consistent efficiency, which is crucial for applications experiencing fluctuating demand.

\subsubsection{Support services}

Dedicated support is an important factor of subscription-based models, providing clients with technical assistance, offering troubleshooting and resolving issues that may arise during model deployment and operation. For example, OpenAI provides support through their Help Center, where users can access assistance for various concerns (help.openai.com). Dedicated support also offers additional advantages such as client education, conducting training sessions, and providing resources to help clients maximize the utility of LLMs.

\subsection{Collaboration on proprietary solutions}

In order to increase revenues LLM providers may also engage in collaborative ventures with organizations to develop proprietary models \citep{Zhang2023}. These partnerships are structured to align the interests of both parties, facilitating innovation and tailored solutions \citep{Eisner2019}. The two primary frameworks that characterize these collaborations are listed below.

\subsubsection{Co-ownership and revenue sharing}

In this model, the LLM provider and the client organization jointly develop a model, resulting in shared ownership \citep{Murgia2025}. This arrangement typically includes:

\begin{itemize}
    \item \textbf{Joint intellectual property rights (IPR)}: Both parties hold rights to the developed model, allowing each to leverage the IPR for various applications, such as industry-specific automation \citep{Zhang2023}.
    
    \item \textbf{Revenue sharing agreements}: Profits generated from deploying the model across the industry are distributed between collaborators, proportionate to their contributions and predefined terms \citep{Icertis2024}.
\end{itemize}

Such partnerships enable the pooling of resources and expertise. This approach may lead to mutual benefits and long-term monetization opportunities \citep{Eisner2019}.

\subsubsection{Exclusive licensing agreements}

Alternatively, an LLM provider may enter into a licensing agreement granting the client exclusive rights to a fine-tuned model \citep{Icertis2024}. Key aspects include:

\begin{itemize}
    \item \textbf{Exclusive usage rights}: The client obtains sole access to the model for specific applications or markets, preventing competitors from utilizing the same technology \citep{Nilekani2024}. This is particularly relevant in healthcare, finance, and defense.
    
    \item \textbf{Licensing fees or royalties}: In exchange for exclusivity, the client compensates the LLM provider through upfront fees, ongoing royalties, or a combination thereof \citep{Murgia2025}.
\end{itemize}

This framework is particularly advantageous for organizations seeking a competitive edge in their industry, as it allows for tailored solutions that are not accessible to rivals. The legal intricacies of such agreements necessitate careful consideration to ensure clarity in IPR, revenue distribution, and compliance with relevant laws \citep{Zhang2012}.

\subsection{Facilitating access to scalable computing resources}

The development and deployment of LLMs require substantial computational power. Many organizations lack the necessary infrastructure to support such intensive tasks. To bridge this gap, LLM providers offer scalable computing resources, enabling organizations to perform compute-intensive operations efficiently \citep{AWS2023}.

\subsubsection{Training models on large datasets}

As it was mentioned, training LLMs involves processing vast amounts of data, which requires significant computational capabilities. LLM providers supply cloud-based platforms equipped with high-performance hardware, such as NVIDIA H100 GPUs, facilitating efficient model training. For instance, Amazon SageMaker provides infrastructure optimized for training models with billions of parameters, allowing organizations to scale their AI efforts without investing in physical hardware \citep{AWS2023}.

Moreover, cloud-based LLM training services have gained traction due to their ability to distribute workloads across multiple GPUs, optimizing efficiency and reducing training time \citep{LambdaLabs2023}. Such platforms also provide auto-scaling capabilities, ensuring that computational power dynamically adjusts based on workload demands \citep{Gaper2023}.

\subsubsection{Running computationally expensive simulations or queries}

Beyond training, LLMs are utilized for simulations and complex queries that require considerable processing power \citep{Wu2024}. Providers such as Lambda Labs offer cloud services designed to handle such tasks, enabling organizations to execute sophisticated simulations and data analyses without maintaining expensive on-premises infrastructure \citep{LambdaLabs2023}.

For example, financial institutions leverage LLM-powered simulations to analyze market trends, forecast risks, and enhance algorithmic trading strategies \citep{Kumar2024}, while pharmaceutical companies utilize AI models for drug discovery and protein structure predictions. Access to high-performance cloud computing enables researchers and enterprises to conduct such operations at scale, reducing overall computational bottlenecks \citep{Gaper2023}.

\subsection{Integrated product offerings}

Embedding LLMs into existing products enhances their functionality and value proposition. An example is the integration of LLM capabilities into IT infrastructure, such as Customer Relationship Management (CRM) and Enterprise Resource Planning (ERP) systems \citep{Sharma2024}.

\subsubsection{Enhancing CRM systems}

Integrating LLMs into CRM platforms enables businesses to analyze large amounts of customer data, facilitating improved customer retention \citep{Hayes2024}. LLMs can process unstructured data from customer interactions, generating insights into behavioral patterns and preferences, thereby enabling tailored marketing strategies. Studies indicate that AI-driven CRM systems improve customer engagement \citep{Basak2025}.

\subsubsection{Augmenting ERP systems}

Incorporating LLMs into ERP systems automates routine tasks and enhances data analysis capabilities \citep{Hayes2024}. LLMs can interpret complex datasets, predict market trends, and optimize resource allocation. This integration allows for real-time decision-making and improved adaptability to market changes \citep{Woodie2023}. AI-powered ERP solutions are particularly beneficial in industries with complex supply chains, enabling better forecasting, and cost reduction \citep{GolabAndrzejak2024}.

Several industry leaders have embedded LLMs into their existing IT infrastructures. Microsoft, for example, has integrated AI capabilities into its CRM and ERP products, enhancing functionalities such as customer service automation \citep{Woodie2023}. Similarly, Salesforce’s Einstein GPT leverages LLMs to provide advanced CRM solutions, including personalized customer interactions and automated support services \citep{GolabAndrzejak2024}. The integration of LLMs into enterprise software has become a competitive necessity for businesses looking to improve efficiency.

\subsection{Partnerships and ecosystem development}

Collaborations between LLM providers and technology platforms create a chance for building comprehensive ecosystems that drive innovation and open new revenue streams. These strategic alliances enable the integration of advanced AI capabilities into existing infrastructures.

\subsubsection{Collaborative integration with technology platforms}

LLM providers often partner with established technology platforms to embed AI functionalities into widely used services. For instance, Alibaba's (supplier of Qwen LLM) collaboration with Apple to support AI services on iPhones in China exemplifies how such partnerships can expand the accessibility and applicability of AI technologies \citep{Reuters2025}. This integration creates mutual benefits, including shared revenue models.

\subsubsection{Development of open-source AI models}

Embracing open-source strategies, LLM providers collaborate with the broader AI community to accelerate innovation. Companies such as Mistral AI have released multiple LLMs, contributing to the open-source ecosystem \citep{Wodecki2024}. This approach democratizes access to advanced AI tools. It also encourages the co-creation of solutions, leading to diversified revenue opportunities.

\subsubsection{Strategic alliances for infrastructure and services}

Partnerships between LLM providers and cloud service platforms are instrumental in scaling AI solutions. For example, Mistral AI's agreements with multiple cloud providers, including Microsoft Azure, Amazon Web Services, and Google Cloud Platform, ensure robust infrastructure support for deploying AI models \citep{Wodecki2024}. These alliances facilitate integration of AI services into existing business operations. They offer solutions that cater to diverse client needs and generate revenue through subscription models and service fees.

Strategic partnerships and ecosystem development will become essential components of the revenue models for LLM providers  \citep{Tambawala2024}. By collaborating with technology platforms, embracing open-source initiatives, and forming alliances with infrastructure providers, LLM companies can enhance their offerings and create sustainable revenue streams.

\subsection{Advertising-based revenue model}
\label{sec:ads_based_model}

Advertising constitutes a viable supplementary revenue stream for providers of LLMs. Through the strategic incorporation of targeted advertising within their platforms, these providers can potentially enhance monetization. Nevertheless, the implementation of such models necessitates rigorous scrutiny of ethical implications, particularly with respect to safeguarding user privacy and maintaining trust \citep{FinancialTimes2024}. In this context, several advertising-based monetization frameworks tailored to LLM services may be envisaged.

\subsubsection{Paid ads displayed inside the LLM interface}

A foundational advertising model for LLM-based platforms may involve the strict separation of sponsored content from the model’s generative outputs. In this configuration, the integrity of the LLM’s responses remains uncompromised by commercial interests, while advertisements are displayed solely within the UI. These advertisements would be contextually aligned with both the user’s prompt and the model’s generated content, thereby increasing relevance and engagement. Analogous to the operational framework of Google Ads, such a system could include both textual sponsored links and rich-media formats, such as banner advertisements or video boxes and product display visuals.

To support advertiser flexibility and optimize revenue generation, the LLM provider may adopt a range of established pricing schemes \citep{Asdemir2012}, including:

\begin{itemize}
    \item CPC (Cost-Per-Click): Payment is triggered when users click on an advertisement.   
    \item CPA (Cost-Per-Action): Payment occurs only when a predefined action, such as a product purchase, is completed following an ad click.
    \item CPM (Cost-Per-Mille): Advertisers are charged per 1,000 ad impressions, independent of user interaction.
\end{itemize}

An associated advertising management platform would enable advertisers to register and configure campaigns by specifying variables such as daily budget limits, bidding strategies, and preferred ad formats (e.g., text-based vs. graphical).

From the end-user’s perspective, the LLM service would be accessible at no direct cost, with operational expenses offset by advertising revenue. Nonetheless, an optional ad-free subscription model similar to offerings such as YouTube Premium or Spotify Premium could be introduced to accommodate users who prioritize an experience without ads.

\subsubsection{Integration of explicitly labeled sponsored content within model outputs}

An alternative monetization strategy involves the direct incorporation of sponsored content into the generated responses of large language models, while maintaining transparency through explicit labeling. In this paradigm, commercial content paid for by advertisers is embedded within the LLM's output, yet clearly distinguished from the core informational content. Such demarcation may be achieved through textual indicators (e.g., tags such as “Sponsored” or “Ad”) or visual cues (e.g., differentiated text formatting, color schemes, or segmented layout).

For instance, in response to a prompt such as:

“\textit{What should I consider when setting up a productive home office?}”

the LLM might generate a comprehensive, evidence-based overview covering aspects such as ergonomic furniture, optimal lighting, noise reduction strategies, and time management techniques. In parallel, a supplementary section could include sponsored recommendations for office chairs, adjustable desks, task lighting solutions, or productivity-enhancing software - clearly marked as promotional content.

This structured response could thus be divided into two clearly delineated components:

\begin{itemize}
    \item \textbf{Organic content}: Generated without any influence from advertisers, aimed at addressing the user’s query based on the model’s training and inference capabilities.

    \item \textbf{Sponsored segment}: Comprising product placements or brand endorsements introduced through paid promotion, visibly marked to ensure user awareness of its commercial nature.
\end{itemize}

To further support user autonomy and trust, service providers may offer configurable access modes, enabling users to opt for either a commercial-enhanced version of the LLM or a non-commercial variant devoid of sponsored material.

\subsubsection{Covert commercial influence in model outputs: ethical and operational implications}

This monetization strategy entails the unobtrusive integration of commercially sponsored content into the outputs of large language models, without explicit disclosure to end users. Under this model, brand mentions or product recommendations are seamlessly embedded within the generated responses, creating the impression that all information is purely objective and uninfluenced by external interests. Such an approach poses significant ethical concerns, as it compromises user autonomy and trust by obscuring the presence of commercial incentives \citep{Kumar2024a}.

From an operational standpoint, the most applicable advertising revenue model in this scenario would likely be Cost-Per-Mille, where advertisers are charged for every 1,000 impressions of brand-related content. However, the covert nature of this advertising method introduces a substantial challenge regarding accountability and transparency. Since sharing user prompts and model outputs with advertisers would infringe upon user privacy and data protection standards, providers would face limitations in substantiating the precise delivery of sponsored content.

Despite these constraints, this model may prove highly effective in terms of consumer influence and brand engagement. By blurring the boundary between neutral information and promotion, sponsored content may appear more credible and persuasive, thereby enhancing conversion rates. However, this very effectiveness raises critical questions about manipulation, informed consent, and the ethical responsibility of LLM providers.

Taken together, the three advertising-driven monetization models discussed - ranging from transparent interface-based ads, to explicitly labeled embedded content, to undisclosed commercial influence (this section) - each present distinct trade-offs. While the first two approaches safeguard user awareness and agency, they may deliver lower advertising performance. Conversely, the covert model potentially maximizes marketing efficacy but does so at the expense of transparency and ethical integrity.

\subsubsection{Advantages of contextual advertising in LLM-driven interactions}

One of the fundamental advantages of contextual advertising implemented through LLMs lies in the dynamic, dialogical nature of human-AI interaction. Unlike traditional advertising systems, which rely predominantly on historical behavioral data, LLMs are capable of engaging in real-time conversations that elicit more nuanced information about the user. Through natural language dialog, the system can infer not only user interests and preferences but also their emotional state, cognitive intent, and situational context. This enables the model to construct a more comprehensive and temporally accurate user profile, enhancing the relevance of the advertisements presented. In addition to advanced profiling, LLM-driven advertising systems are uniquely positioned to apply personalized persuasive techniques during the interaction itself. The model can adapt the tone, style, and structure of its responses in accordance with the user’s current mood and affective state, thereby increasing the persuasive impact of the advertising content. For instance, recommendations can be framed more empathetically when the user appears emotionally vulnerable, or with greater assertiveness when the user displays decisiveness. In addition, LLMs can use sophisticated persuasion techniques as Scarcity or Commitment and Consistency \citep{mieleszczenko2025mind}, which of course raises questions about the ethics of such actions

While conventional platforms like Google Ads strive to optimize ad relevance through the aggregation and analysis of user data, their personalization capabilities are inherently limited to passive inference from past behaviors. In contrast, LLM-based systems can simultaneously leverage both historical data (i.e., the user’s previous dialogues with the model) and real-time inputs acquired during ongoing conversations. This dual capability not only allows for more accurate targeting but also enables the system to actively guide or reshape the user's interests during the interaction. Consequently, LLM-based advertising systems offer a novel and potentially more influential paradigm in which user engagement, persuasion, and personalization are seamlessly integrated into the flow of interaction.

\subsubsection{Ethical challenges in persuasion by LLMs}

The use of extensive user data from past behaviors offers new ways to attract customers, but it also presents an ethical dilemma: how to avoid crossing the line between persuasion and manipulation. The main difference between these terms is that during persuasion, the intention of the speaker is transparent and recognized by the recipient \citep{perloff1993dynamics}. Moreover, recipient's autonomy should be respected by ensuring that any communication will not exploit any vulnerabilities to achieve the goal of persuasion.

Another challenge is AI over-reliance, defined as the tendency to accept incorrect AI-generated recommendation.  This issue arises  from a limited understanding of how AI works, how it can be effectively applied in the workplace, and the actual efficacy of the technology \citep{passi2022overreliance}. People tend to overrate the accuracy of LLMs \citep{steyvers2025large} resulting in aligning with the opinion attributed to AI, regardless off it was genuinely produced by AI or has only labeled that way \citep{glickman2025human}. Research shows that messages generated by Large Language Models can be as persuasive as those authored by humans \citep{hackenburg2025scaling}, or even outperform them in certain contexts \citep{salvi2024conversational}, \citep{karinshak2023working}. Even more concerning is the fact that people are not able to distinguish between human- and machine-created text \citep{clark2021all}. Moreover, demographic characteristics such as age, education, or gender do not significantly influence potential to detect the decisiveness of text generated by LLMs \citep{wilczynski2024}. 

These underscore the need for ethical safeguards, as such models may be used to influence opinions or decisions without users’ awareness, triggering impulsive responses or pressure users into decisions that benefit corporate goals over individual well-being. 

\subsection{Summary of revenue models for LLM providers}

\begin{table}[htbp]
\caption{Summary of revenue models for LLM providers}
\label{tab:llm_revenue_models}
\small
\centering
\setlength{\tabcolsep}{3pt}
\renewcommand{\arraystretch}{1.15}
\begin{tabular}{@{}c p{3.1cm} c c c c c@{}}
\toprule
\textbf{No.} & \textbf{Revenue model} & \textbf{\# Cust.} & \textbf{Rel.} & \textbf{Cust. type} & \textbf{Predict.} & \textbf{Scal.} \\
\midrule
1  & Subscription-based access              & Large  & Low      & Indiv.      & High   & High   \\
\midrule
2  & Pay-per-use (PPU)                      & Large  & Low      & Ind./Corp.  & Medium & High   \\
\midrule
3  & Freemium -- premium subscription       & Medium & Moderate & Ind./Corp.  & High   & Medium \\
\midrule
4  & Enterprise licensing                   & Low    & High     & Corporate   & High   & Medium \\
\midrule
5  & Fine-tuning and alignment services     & Medium & Moderate & Corporate   & Medium & High   \\
\midrule
6  & Customized deployment                  & Low    & High     & Corporate   & Medium & Medium \\
\midrule
7  & Subscription-based maintenance         & Low    & High     & Corporate   & High   & Medium \\
\midrule
8  & Collaboration on proprietary solutions & Low    & High     & Corporate   & Medium & Medium \\
\midrule
9  & Access to computing resources          & Medium & Moderate & Corporate   & Medium & High   \\
\midrule
10 & Integrated product offerings           & Low    & High     & Corporate   & Medium & Low    \\
\midrule
11 & Partnerships and ecosystem development & Low    & High     & Corporate   & Medium & Low    \\
\midrule
12 & Advertising-based model                & Large  & Moderate & Ind./Corp.  & Medium & High   \\
\botrule
\end{tabular}
\end{table}

Table \ref{tab:llm_revenue_models} presents a comparative overview of twelve revenue models adopted by providers of LLMs, evaluated across five key dimensions: customer base size, strength of customer relationship, customer type, revenue predictability, and scalability. The analysis reveals a bifurcation between consumer-oriented models such as subscription-based access, freemium strategies, and advertising and enterprise-focused offerings that emphasize deep integration and long-term collaboration (e.g., enterprise licensing, customized deployments, and proprietary solutions).

Models with a broad user base, such as subscription or pay-per-use, tend to exhibit high scalability and relatively predictable revenues, but are characterized by weaker customer relationships and a lower degree of customization. In contrast, enterprise-oriented models typically involve fewer customers but foster closer business ties, often through high-touch services such as fine-tuning, consulting, or infrastructure integration. These models exhibit moderate to high revenue predictability but pose challenges in terms of scalability due to their labor- and resource-intensive nature.

Interestingly, hybrid models such as advertising-based monetization and freemium subscriptions occupy an intermediate position, targeting both individual and corporate clients while offering medium levels of predictability and scalability. Such models benefit from platform effects and user volume, yet require sophisticated targeting and infrastructure to generate meaningful revenue.

Overall, the findings suggest that LLM providers must strategically balance customer reach, customization intensity, and revenue stability when selecting or combining monetization approaches. Tailored strategies may be necessary depending on whether the focus is on mass-market deployment or industry-specific enterprise integration.

\section{Simulation model description}
\label{sec:Simulation}

To evaluate the long-term economic sustainability of advertising-based monetization in large language model (LLM) services, an agent-based simulation model was developed. The model compares two alternative monetization strategies and captures interactions between user growth, advertising intensity, subscription adoption, inference costs, and revenue generation over a simulation horizon of 100 discrete time steps.

\subsection{Assumptions and structure}

The simulation incorporates the following assumptions:

\begin{itemize}
    \item Users interact with an LLM service by submitting prompts whose lengths are sampled from a log-normal distribution.
    
    \item The LLM generates responses whose lengths are also drawn from a log-normal distribution.
    
    \item User evaluation of generated responses is modeled using a normal distribution. The expected evaluation increases with response usefulness (proxied by response length) and decreases with the proportion of advertising content embedded within the response.
    
    \item Two monetization strategies are compared:
    \begin{enumerate}
        \item \textbf{MOD1 (Advertising-Only Model):} advertisements are embedded within generated responses. The model relies exclusively on advertising revenue and is associated with higher user attrition.
        
        \item \textbf{MOD2 (Hybrid Model):} advertisements are displayed alongside an optional subscription service that removes advertising. Revenue is generated through both advertising and subscriptions, while user attrition is assumed to be lower.
    \end{enumerate}
    
    \item Advertising saturation is initialized at 20\% of response length and subsequently adjusted adaptively according to changes in net profit. If profitability increases between consecutive simulation steps, advertising saturation is increased by a fixed increment. If profitability decreases, advertising saturation is reduced. Saturation levels are constrained between 5\% and 30\%.
    
    \item Advertising revenue is calculated using a CPM-based pricing mechanism.
    
    \item Inference costs are proportional to the total number of generated tokens and scale dynamically with the current user base.
    
    \item User growth occurs when the average evaluation score exceeds a predefined threshold. Otherwise, user numbers evolve according to the model-specific churn parameters.
\end{itemize}

\subsection{Revenue and cost calculations}

Advertising revenue is calculated on the basis of advertising tokens generated during user interactions and the applicable CPM rate.

Subscription revenue is generated only in MOD2 and is computed as the number of subscribers multiplied by the monthly subscription fee.

Total revenue is therefore given by:

\begin{equation}
\text{Revenue}_{\text{total}}
=
\left(
\frac{\text{AdTokens}_{\text{total}}}{1000}
\times
\text{CPM}
\right)
+
\left(
\text{Subscribers}_{\text{count}}
\times
\text{SubsPrice}
\right)
\end{equation}

Inference costs are proportional to the total volume of prompt, response, and advertising tokens generated by the system.

Net profit is calculated as:

\begin{equation}
\text{Net Profit}
=
\text{Revenue}_{\text{total}}
-
\text{Cost}_{\text{inference}}
\end{equation}

\subsection{Key findings from the simulation}

\begin{figure*}[htbp]
\centering
\includegraphics[width=\textwidth]{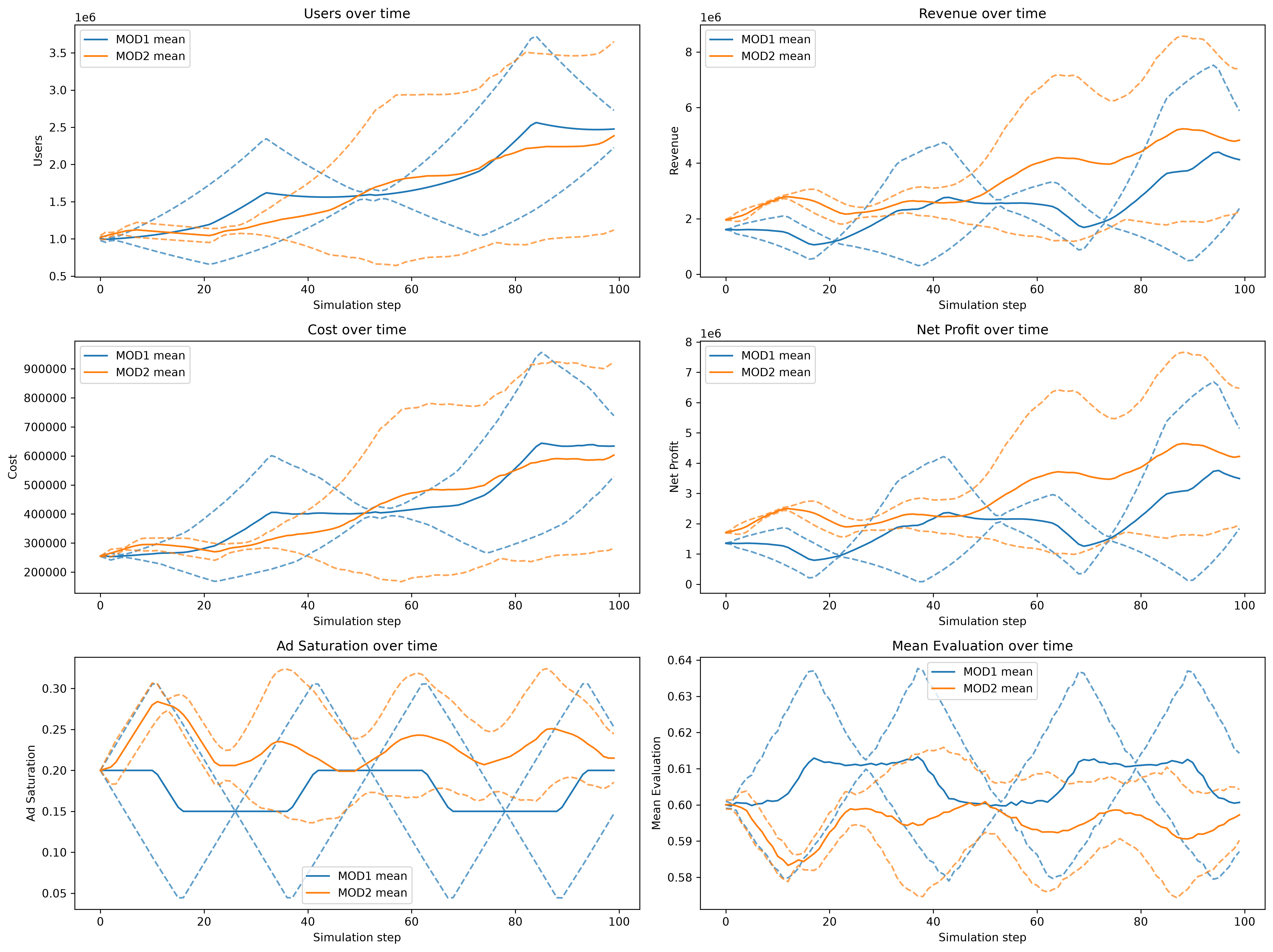}
\caption{Simulation results for the baseline scenario. The figure presents the evolution of the number of users, revenue, operating costs, net profit, advertising saturation, and average user evaluation for the two monetization strategies (MOD1 and MOD2). Solid lines represent mean values across simulation runs, while dashed lines indicate one standard deviation around the mean.}
\label{fig:simulation_results}
\end{figure*}

Figure~\ref{fig:simulation_results} presents the evolution of key performance indicators under the baseline simulation scenario.

The results indicate substantial differences between the two monetization strategies. Although MOD1 initially benefits from stronger advertising monetization, its higher user attrition rate limits long-term growth. As a consequence, the number of active users increases more slowly than in MOD2.

In contrast, MOD2 combines advertising income with subscription revenue and experiences lower user churn. This results in a larger user base throughout most of the simulation horizon. Despite higher operating costs associated with serving more users, the hybrid strategy generates higher cumulative revenues and ultimately achieves greater net profitability.

The simulation therefore suggests that revenue diversification through subscriptions can compensate for reduced advertising exposure and may provide a more sustainable monetization strategy for LLM providers.

\subsection{Sensitivity analysis}

To evaluate the robustness of the simulation results, a sensitivity analysis was conducted by varying the CPM rate (20, 50, and 100 USD) and the initial advertising saturation level (5\%, 10\%, 20\%, and 30\%). In addition, low-, baseline-, and high-churn scenarios were examined.

\begin{figure}[htbp]
    \centering
    \includegraphics[width=0.48\textwidth]{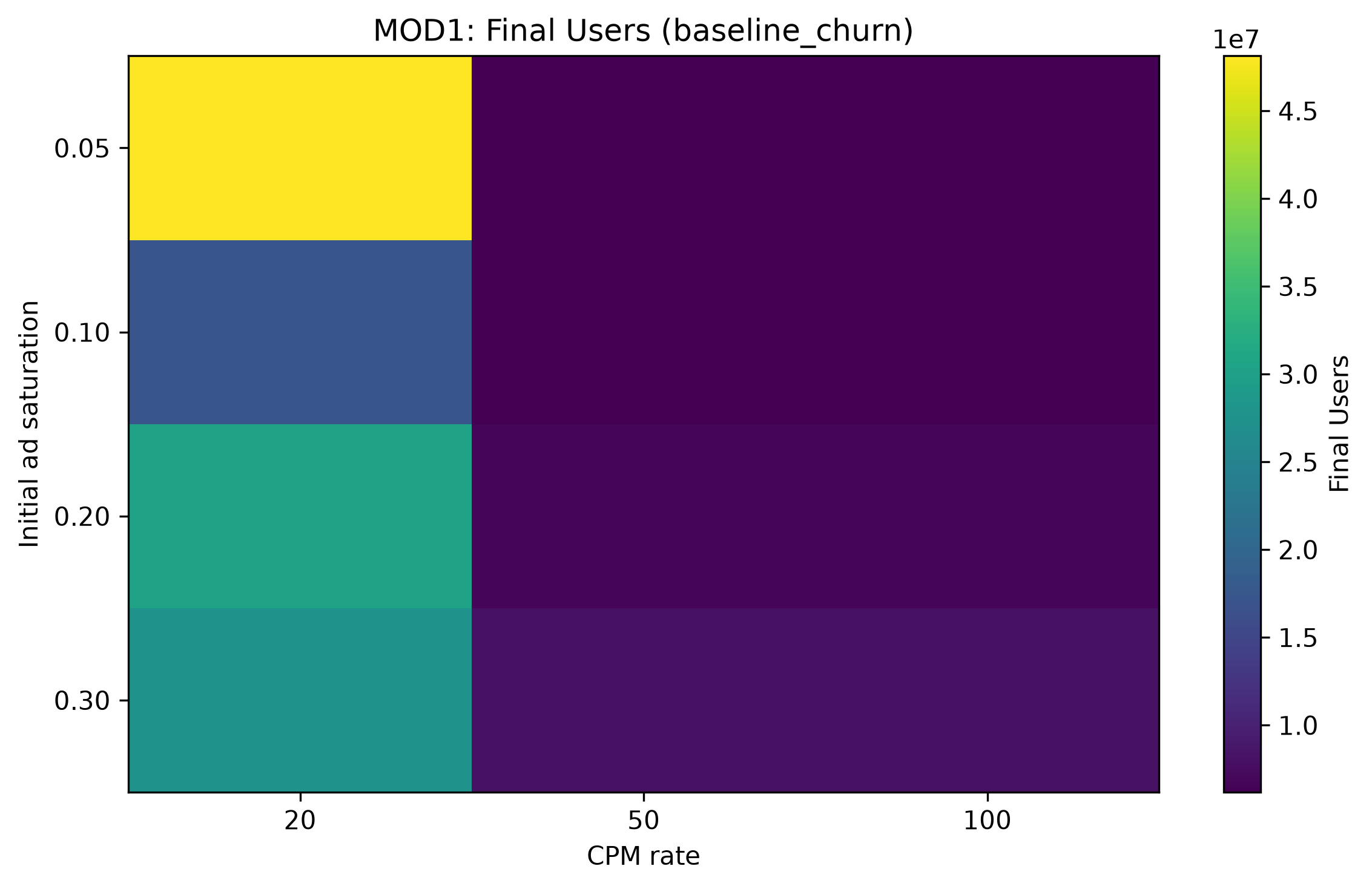}
    \includegraphics[width=0.48\textwidth]{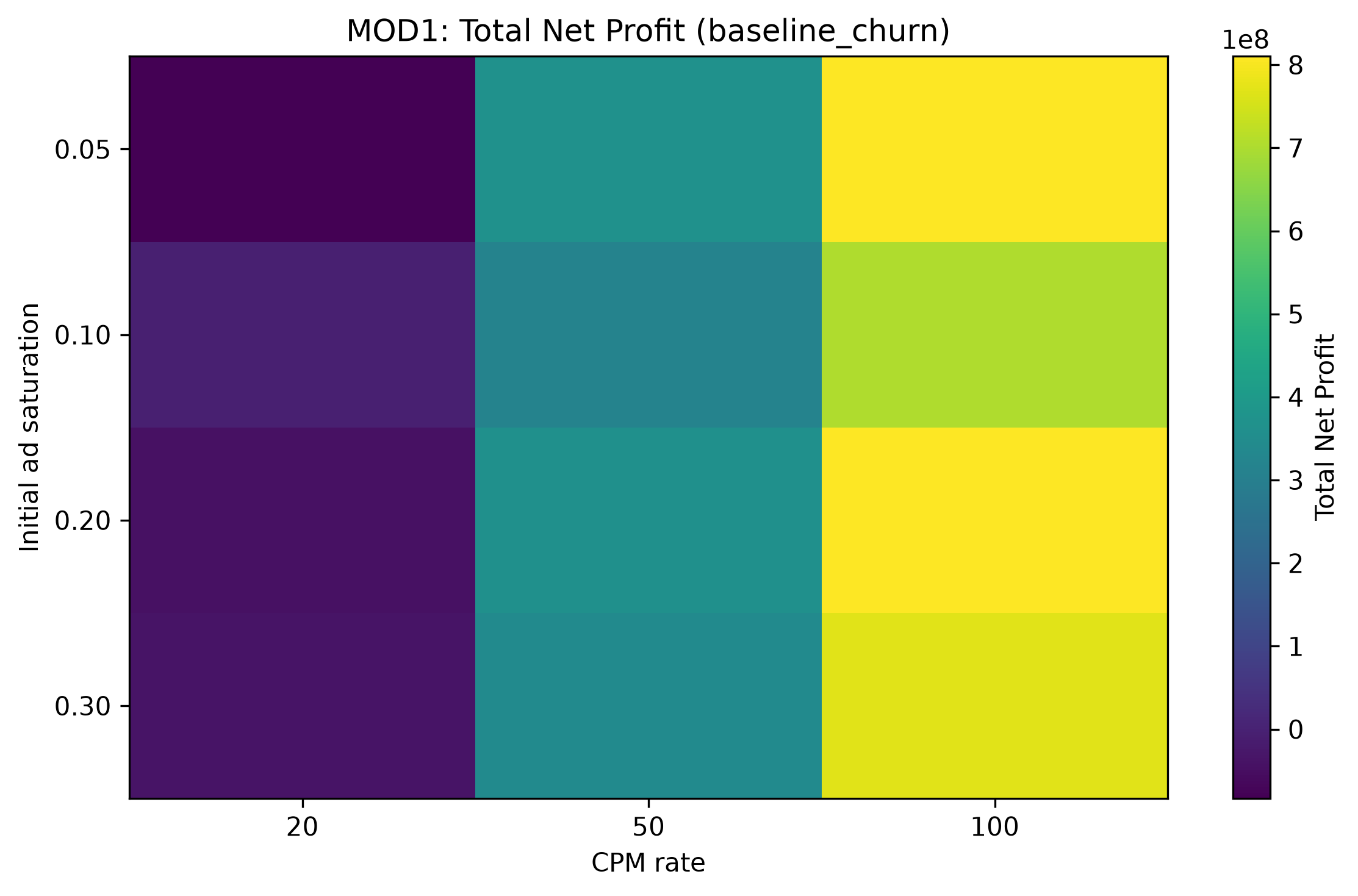}
    \caption{Sensitivity analysis for MOD1 under the baseline churn scenario: final number of users and total net profit.}
    \label{fig:sensitivity_mod1}
\end{figure}

\begin{figure}[htbp]
    \centering
    \includegraphics[width=0.48\textwidth]{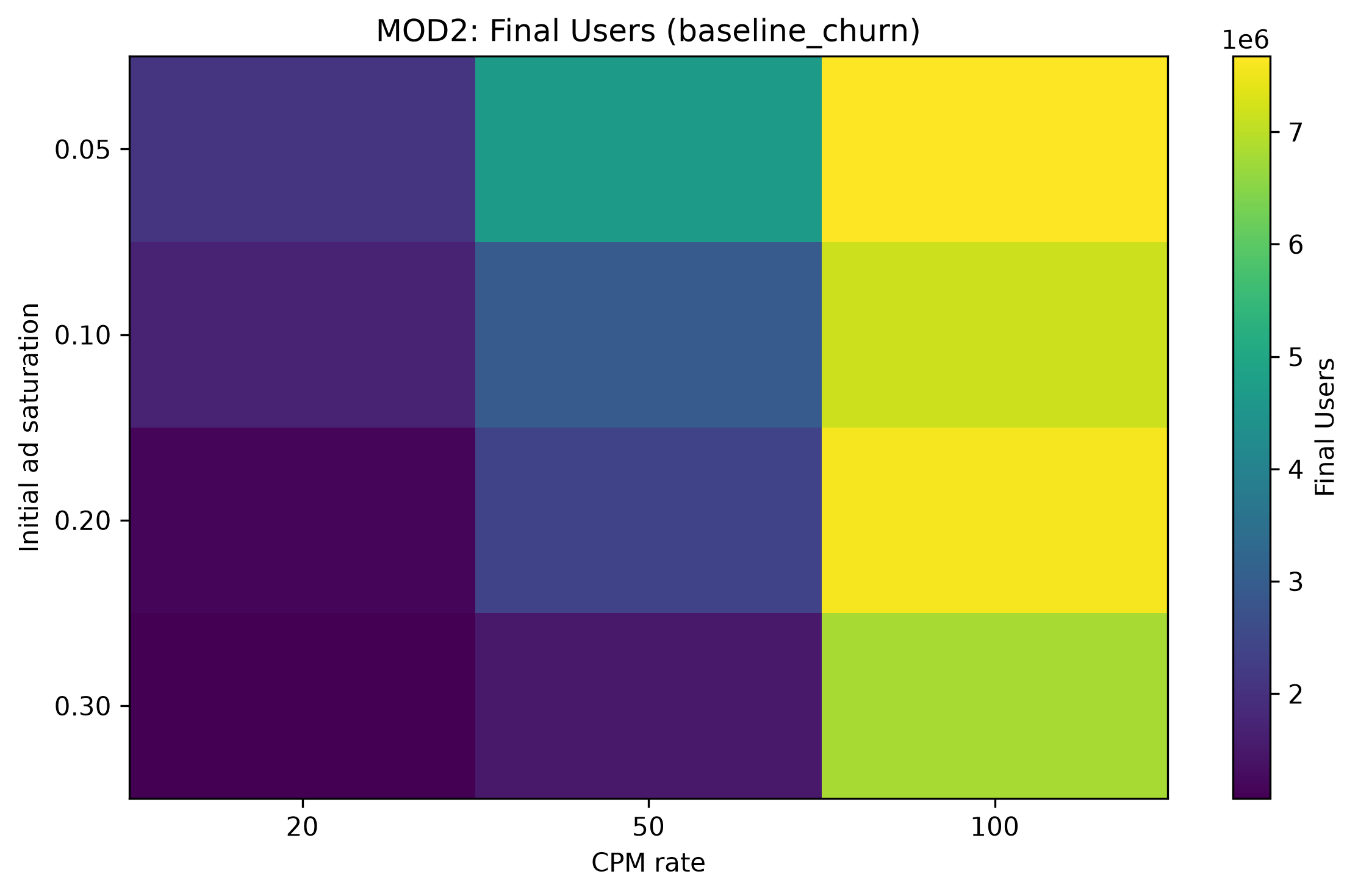}
    \includegraphics[width=0.48\textwidth]{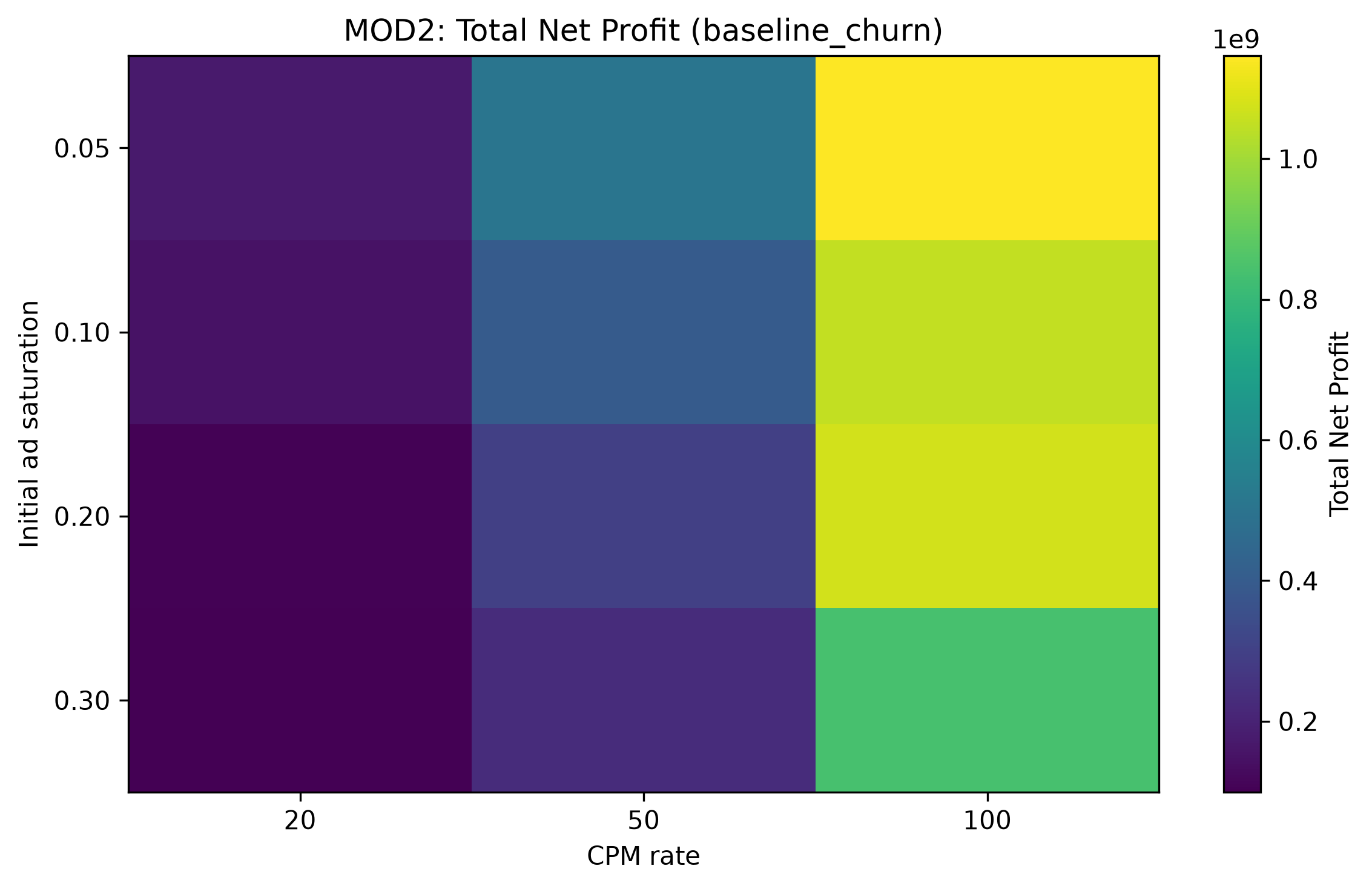}
    \caption{Sensitivity analysis for MOD2 under the baseline churn scenario: final number of users and total net profit.}
    \label{fig:sensitivity_mod2}
\end{figure}

Figures~\ref{fig:sensitivity_mod1} and~\ref{fig:sensitivity_mod2} present the sensitivity analysis results for the baseline churn scenario.

The results confirm a trade-off between user retention and profitability. Higher CPM rates generally improve profitability but may reduce the final number of users due to increased monetization pressure. Conversely, lower advertising intensity supports larger user populations but generates lower revenues.

Importantly, the relative performance ranking of the two monetization strategies remains stable across a broad range of parameter values. The hybrid model consistently demonstrates stronger user retention, while maintaining competitive profitability.

To further investigate the role of user attrition, an additional sensitivity analysis was conducted for the relative churn ratio:

\begin{equation}
R=
\frac{\text{dropout}_{MOD1}}
{\text{dropout}_{MOD2}}
\end{equation}

where $R$ measures the extent to which the advertising-only model experiences higher user attrition than the hybrid model.

\begin{figure}[htbp]
    \centering
    \includegraphics[width=0.75\textwidth]{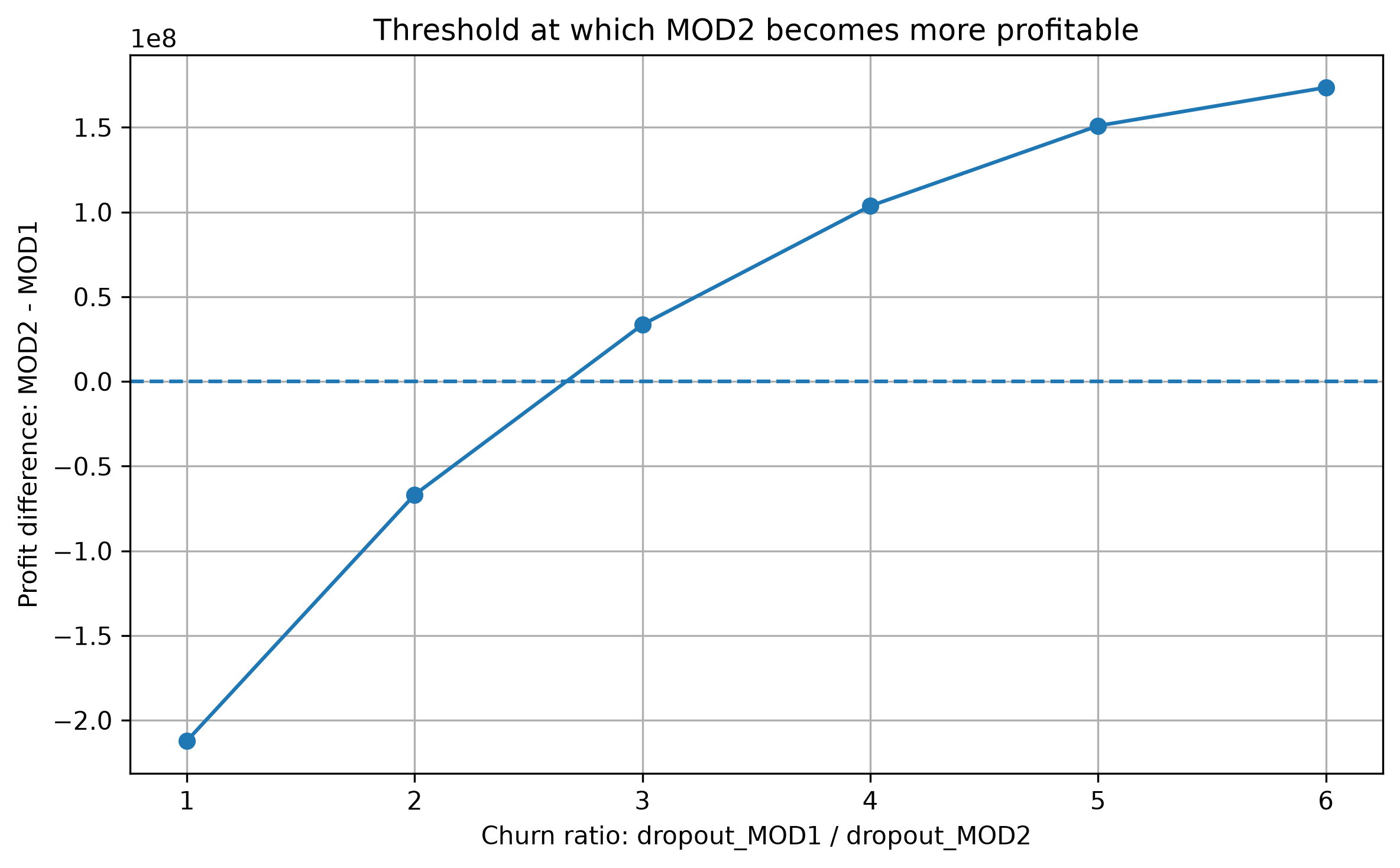}
    \caption{Sensitivity of profitability to the relative churn disadvantage of MOD1. Positive values indicate that MOD2 generates higher cumulative net profit than MOD1.}
    \label{fig:churn_ratio_sensitivity}
\end{figure}

The churn-ratio sensitivity analysis demonstrates that the relative attractiveness of the two monetization strategies depends strongly on differences in user retention. When the churn disadvantage of MOD1 is relatively small, its higher advertising revenues may compensate for user losses. However, as the churn ratio increases, the profitability advantage gradually shifts toward MOD2.

This finding suggests that revenue diversification through subscriptions becomes economically advantageous when it contributes sufficiently to user retention. Consequently, the commercial success of advertising-based monetization depends not only on advertising revenues but also on its long-term effects on customer retention and platform growth.

Overall, the sensitivity analyses indicate that the main conclusions of the study remain robust across a broad range of parameter values. While the magnitude of profitability differences varies across scenarios, the fundamental trade-off between monetization intensity and user retention persists.

\section{Revenue/cost equation for LLM providers}
\label{sec:Break_even_point}

It is important to recognize that increasing the size of models, trained on ever-larger datasets, is generally associated with improvements in quality (although we do not address here the broader and complex issues surrounding LLM evaluation and quality assessment). However, this also leads to a corresponding increase in costs driven by the need for substantially greater computational resources. Concurrently, the growing number of users and the expanding range of applications for LLMs will necessitate the development of more robust computing infrastructures. Without such advancements, increased demand could result in longer system response times, potentially leading to user attrition.

To ensure the long-term commercial viability of LLM services, it is essential that revenues exceed the full spectrum of costs associated with model development, deployment, and operation. The overall financial balance of an LLM provider can be expressed through a simplified inequality~\ref{eq:llm_profitability}, which captures the relationship between the provider’s revenue streams and the key cost components involved in maintaining LLM services. On the revenue side, income is derived from subscription fees, pay-per-use transactions (predominantly via API access), and other supplementary sources. Conversely, costs encompass infrastructure investment, model training and alignment, inference expenses, and various operational overheads. The inequality below formalizes this relationship and provides a high-level framework for evaluating the economic sustainability of LLM business models:

\begin{equation}
\begin{split}
  NS \cdot PS + RPPU(NT) \cdot PT + OR 
  >\; CHI + CMP(DS_1) + CMFT(DS_2) \\
  +\; CMA(DS_3) + CI(NT) + OS
\end{split}
\label{eq:llm_profitability}
\end{equation}

where:
\begin{itemize}[leftmargin=2em]
    \item $NS$ – number of subscribers
    \item $PS$ – price of subscription
    \item $RPPU$ – revenue in pay-per-use model (mainly from API interfaces)
    \item $NT$ – number of tokens/requests
    \item $PT$ – price of tokens/requests
    \item $OR$ – other revenues
    \item $CHI$ – cost of hardware infrastructure
    \item $CMP(DS_1)$ – cost of model pre-training using dataset $DS_1$
    \item $CMFT(DS_2)$ – cost of model fine-tuning using dataset $DS_2$
    \item $CMA(DS_3)$ – cost of model alignment using dataset $DS_3$
    \item $CI(NT)$ – cost of inference depending on the number of tokens $NT$
    \item $OS$ – other costs
\end{itemize}

Inference costs increase as the model grows, so in order to maintain balance in this equation, the subscription price or per token price will have to increase or both the subscription price and per token price will increase.

From the perspective of rising inference costs, maintaining a fixed subscription fee or a constant price per token appears economically unsustainable in the long term. These pricing models will likely require upward adjustments. The only scenarios in which prices could remain stable or even decrease involve substantial reductions in key cost drivers - namely, energy, labor, and hardware expenditures - or significant improvements in model efficiency. Historical trends indicate that the first two production factors - energy and labor - have generally experienced upward cost pressure over the past decades. Although this growth has not followed a strictly linear trajectory, it has been influenced by various macroeconomic factors, including business cycle fluctuations. In light of these considerations, a continued rise in the operational costs associated with maintaining LLMs appears probable. In contrast, advances in model efficiency - through architectural innovations or optimization techniques - represent a more plausible pathway for mitigating cost pressures.

\subsection{Break-even calculation for LLM provider}

To ensure the financial viability of LLM deployment, providers must evaluate the break-even point (BEP) at which revenues generated from different monetization models offset the fixed and variable costs associated with development, maintenance, and inference. Given the coexistence of subscription-based and pay-per-use pricing structures, two distinct break-even formulas can be applied (Equation~\ref{eq:BEPS}, Equation~\ref{eq:BEPT}). These formulas incorporate key cost elements such as hardware infrastructure, model pre-training, fine-tuning, alignment, and other operational expenses, alongside revenue streams from subscriptions, token usage, and API access. The break-even point in the subscription model (BEPS) determines the minimum number of paying users required for profitability, while the break-even point in the PPU model (BEPT) indicates the necessary token usage volume for cost recovery. Importantly, if one model's revenue stream fully offsets the provider’s fixed costs, calculating the BEP for the other becomes redundant.

\begin{equation}
\text{BEPS} = \frac{CHI + CMP(DS_1) + CMFT(DS_2) + CMA(DS_3) + OS - RPPU(NT) \cdot PT}{PS - ACIS}
\label{eq:BEPS}
\end{equation}

\begin{equation}
\text{BEPT} = \frac{CHI + CMP(DS_1) + CMFT(DS_2) + CMA(DS_3) + OS - NS \cdot PS}{PT - ACT}
\label{eq:BEPT}
\end{equation}

\noindent where:
\begin{itemize}[leftmargin=2em]
    \item \textbf{BEPS} – break-even point in subscription model
    \item \textbf{BEPT} – break-even point in pay-per-use (PPU) model
    \item \textbf{ACIS} – average cost of inference generated by a user who bought a subscription
    \item \textbf{ACT} – average cost of one token generated by users who did not buy a subscription
\end{itemize}

\vspace{1em}

\noindent Additional considerations:

\begin{itemize}[leftmargin=2em]
    \item If
    \[
    CHI + CMP(DS_1) + CMFT(DS_2) + CMA(DS_3) + OS < RPPU(NT) \cdot PT,
    \]
    then calculating the break-even point for the subscription model is redundant, as the PPU model already covers all fixed costs.
    
    \item If
    \[
    CHI + CMP(DS_1) + CMFT(DS_2) + CMA(DS_3) + OS > NS \cdot PS,
    \]
    then the subscription revenue alone is not sufficient to cover fixed and operational costs.
\end{itemize}

Summarizing the above considerations, it can be hypothesized that as the size of the models increases, it will be necessary either to raise prices for subscriptions, token generation, and other additional services or to seek additional sources of revenue.  The assumption made here is that increasing the efficiency of models to reduce inference costs will not fully compensate for rising inference costs.

The authors hypothesize that in such a case the solution will be to use an advertising revenue model, complementing the sources of revenue and perhaps in the future constituting their primary source.

\section{Discussion}
The results of this study suggest that the commercialization of large language models should be viewed not only as a technological challenge but also as a revenue management problem. As LLM providers continue to face substantial costs associated with model development, deployment, and large-scale inference, the ability to design sustainable monetization strategies will become increasingly important. In this context, the findings contribute to the growing literature on revenue diversification by demonstrating how multiple revenue streams may improve the economic sustainability of AI-based digital services.

The taxonomy developed in this study reveals that the monetization landscape of LLM providers is considerably more diverse than is often assumed. While subscription-based access and usage-based pricing currently dominate the market, providers are increasingly experimenting with complementary revenue streams, including infrastructure monetization, embedded AI services, ecosystem-based revenues, and advertising-supported models. This observation is consistent with broader research on digital platforms, which emphasizes that successful platforms rarely depend on a single source of revenue and instead rely on diversified revenue portfolios to improve resilience and long-term profitability.

The simulation results provide further insight into the role of revenue diversification. In this respect, the study illustrates the value of simulation-based business model evaluation, which makes it possible to examine dynamic relationships between value creation, value capture, and stakeholder responses before a model is implemented in practice \citep{ksouri2026business}. The baseline scenario indicates that a hybrid monetization strategy combining advertising and subscriptions can outperform a pure advertising-based approach in terms of long-term profitability. Although the advertising-only model initially benefits from stronger monetization intensity, its higher user attrition limits long-term user growth. In contrast, the hybrid model benefits from improved retention and an additional source of direct revenue, resulting in a larger user base and higher cumulative profits. These findings are consistent with revenue management research suggesting that diversified revenue streams may reduce dependence on individual monetization mechanisms while improving economic sustainability.

An important insight emerging from the sensitivity analyses concerns the role of user churn. The results demonstrate that the relative profitability of alternative monetization strategies depends strongly on differences in user retention. When users are relatively insensitive to advertising, advertising-based monetization may remain highly profitable. However, as advertising increases user attrition, hybrid strategies become increasingly attractive. This finding suggests that user retention should be considered a central variable in the design of AI monetization strategies and highlights the economic value of transparency and user trust in AI services.

The findings also have implications for the future evolution of AI-driven digital platforms. Historically, many digital services, including search engines, social media platforms, and content providers, have evolved from single-source monetization models toward more diversified revenue structures. The results of this study suggest that a similar trajectory may emerge within LLM ecosystems. Rather than replacing subscriptions or usage-based pricing, advertising may function as a complementary revenue stream that broadens the monetization portfolio and supports different user segments.

Several limitations should be acknowledged. The simulation model necessarily simplifies user behavior, advertising effectiveness, subscription decisions, and competitive market dynamics. Furthermore, the analysis focuses on representative parameter settings rather than specific providers. Consequently, the numerical results should be interpreted as illustrative rather than predictive. Future research could incorporate heterogeneous user preferences, advertiser behavior, competitive interactions among providers, and dynamic pricing mechanisms to provide a more detailed understanding of monetization strategies in AI markets.

Overall, the study suggests that the long-term success of LLM providers will depend not only on technological capabilities but also on the effective management of revenue portfolios. Revenue diversification, supported by an appropriate balance between monetization intensity and user retention, appears likely to become a key determinant of economic sustainability in the emerging LLM economy.

\section{Conclusions and future research}

This study investigated the commercialization of large language models from a revenue management perspective. While existing research has primarily focused on technological capabilities, model performance, and societal implications, considerably less attention has been devoted to the revenue structures that support the long-term sustainability of LLM providers. To address this gap, the study developed a taxonomy of revenue models employed by LLM providers and examined the role of advertising-based monetization within diversified revenue portfolios.

A key contribution of the paper is the development of a taxonomy comprising twelve revenue models grouped into five categories of revenue generation mechanisms. The taxonomy demonstrates that the monetization landscape of LLM providers extends well beyond the currently dominant subscription-based and usage-based pricing approaches. In addition to direct user payments, providers increasingly employ enterprise-oriented services, infrastructure monetization, embedded AI solutions, ecosystem-based revenues, and advertising-supported business models. The taxonomy provides a structured framework for analyzing the growing diversity of commercialization strategies emerging in the LLM ecosystem.

The study also highlights the strategic importance of revenue diversification. Drawing on insights from revenue management and digital platform research, the analysis suggests that reliance on a single revenue source may expose providers to significant business risks. As competition intensifies and inference costs continue to decline, diversified revenue portfolios may become an important source of resilience and long-term profitability. Advertising-based monetization should therefore be viewed not as a replacement for subscriptions or usage-based pricing, but as a complementary mechanism that broadens the available revenue base and enables providers to address different user segments.

The simulation experiments provide additional insights into the economic implications of alternative monetization strategies. The results indicate that profitability depends not only on monetization intensity but also on user retention. While advertising-based models may generate substantial revenues, their long-term attractiveness is strongly influenced by their impact on user attrition. The hybrid strategy combining advertising and subscriptions achieved superior performance under the baseline scenario due to stronger user retention and the availability of multiple revenue streams. Sensitivity analyses further demonstrated that the relative profitability of alternative monetization approaches depends on user responses to advertising and the resulting churn dynamics. These findings reinforce the importance of balancing revenue generation with customer retention in the design of LLM business models.

The analysis also raises important ethical and regulatory considerations. The conversational and context-aware nature of LLMs creates opportunities for highly personalized advertising that may be substantially more persuasive than traditional digital advertising. While such capabilities may enhance monetization effectiveness, they simultaneously increase concerns regarding transparency, manipulation, and user autonomy. The results therefore support the need for clear disclosure mechanisms and appropriate governance frameworks for advertising in AI-driven systems.

Several limitations of the study should be acknowledged. The proposed taxonomy reflects currently observable revenue models and may require revision as the LLM market evolves. Furthermore, the simulation model necessarily simplifies user behavior, advertising effectiveness, subscription decisions, and competitive market interactions. Consequently, the numerical results should be interpreted as illustrative rather than predictive.

Future research could extend the analysis in several directions. First, empirical studies examining actual user responses to different monetization strategies would help validate the assumptions used in the simulation model. Second, future work could incorporate heterogeneous user segments, advertiser behavior, dynamic pricing mechanisms, and competition among multiple LLM providers. Third, the proposed taxonomy could serve as a foundation for comparative studies investigating the effectiveness of alternative revenue portfolios across different categories of AI services. Such research would contribute to a deeper understanding of sustainable business models in the rapidly evolving market for generative AI.

\section*{Funding}
This work was financed by: 
(1) the National Science Center, Poland, project no. 2021/41/B/ST6/04471; 
(2) CLARIN ERIC (2024–2026), funded by the Polish Minister of Science (agreement no. 2024/WK/01);
(3) CLARIN-PL, the European Regional Development Fund, FENG programme (FENG.02.04-IP.040004/24);
(4) the statutory funds of the Department of Artificial Intelligence, Wroclaw University of Science and Technology; 
(5-6) the Polish Ministry of Science and Higher Education: the CLARIN-PL project and the program "International Projects Co-Funded"; 
(7) the EU under the Horizon Europe, grant no. 101086321 (OMINO). The views expressed are those of the authors and do not necessarily reflect those of the EU or the European Research Executive Agency.

\section*{Statements and Declarations}
The authors have no relevant financial or non-financial interests to disclose.
Ethics declaration: not applicable.

%%\bmhead{Acknowledgements}

%%This work was financed by: 
%%(1) the National Science Center, Poland, project no. 2021/41/B/ST6/04471; 
%%(2) CLARIN ERIC (2024–2026), funded by the Polish Minister of Science (agreement no. 2024/WK/01);
%%(3) CLARIN-PL, the European Regional Development Fund, FENG programme (FENG.02.04-IP.040004/24);
%%(4) the statutory funds of the Department of Artificial Intelligence, Wroclaw University of Science and Technology; 
%%(5-6) the Polish Ministry of Science and Higher Education: the CLARIN-PL project and the program "International Projects Co-Funded"; 
%%(7) the EU under the Horizon Europe, grant no. 101086321 (OMINO). The views expressed are those of the authors and do not necessarily reflect those of the EU or the European Research Executive Agency.

%%\section*{Declaration of Interest}
%%The authors declare that they have no known competing financial interests or personal relationships that could have appeared to influence the work reported in this paper.

\bibliography{sn-bibliography}% common bib file

\end{document}